\documentclass[11pt]{article}
\usepackage[final]{acl}

\usepackage{times}
\usepackage{latexsym}
\usepackage[T1]{fontenc}
\usepackage[utf8]{inputenc}
\usepackage{microtype}
\usepackage{inconsolata}
\usepackage{graphicx}

\usepackage{booktabs}
\usepackage{xcolor}
\usepackage{colortbl}
\definecolor{ovl}{RGB}{31,94,160}
\usepackage{amsmath}
\usepackage{xspace}
\usepackage{cleveref}
\usepackage{tikz}
\usetikzlibrary{positioning,fit,backgrounds,calc,arrows}

\usepackage{xcolor}

\newcommand{\africc}{AfriCC\xspace}
\newcommand{\africcseed}{AfriCC-Seed\xspace}
\newcommand{\fw}{FineWeb-2\xspace}
\newcommand{\lang}[1]{\texttt{#1}}

\title{\africc: A Community-Seeded, Quality-Filtered Common Crawl Corpus for 254 African Languages}

\author{
  \textbf{Idris Abdulmumin\textsuperscript{1}},
  \textbf{Atnafu Lambebo Tonja\textsuperscript{2}},
  \textbf{Shamsuddeen Hassan Muhammad\textsuperscript{3}},
\\
  \textbf{Seid Muhie Yimam\textsuperscript{4}},
  \textbf{Faisal Muhammad Adam\textsuperscript{5}},
  \textbf{Xuanli He\textsuperscript{6}},
  \textbf{Verrah Otiende\textsuperscript{7}},
\\
  \textbf{Emmanuel Rassou\textsuperscript{8}},
  \textbf{Yusuf Aliyu},
  \textbf{Yasmin Moslem\textsuperscript{9}},
  \textbf{Ayodele Awokoya\textsuperscript{10,11}},
\\
  \textbf{Tadagbé Péniel Laurel Dhossou\textsuperscript{12}},
  \textbf{Tadesse Destaw Belay\textsuperscript{13}},
  \textbf{Muhidin Mohamed},
\\
  \textbf{Segun Aroyehun\textsuperscript{14}},
  \textbf{Oyinkansola Onwuchekwa\textsuperscript{15}},
  \textbf{Adamu Lawan\textsuperscript{16}},
  \textbf{Bruhan Kyomuhendo},
\\
  \textbf{Gebrekirstos G. Gebremeskel},
  \textbf{Kamohelo Makaaka\textsuperscript{17}},
  \textbf{Patrick Tenga Shako},
\\
  \textbf{Carol Muchemi},
  \textbf{Derartu Dagne},
  \textbf{Minyechil Alehegn},
  \textbf{Muhammad Musa Isa},
\\
  \textbf{Obinna Okoyeigbo},
  \textbf{Arthur Kakande},
  \textbf{Atiku Abubakar},
  \textbf{Chisom Winifred Anene},
\\
  \textbf{Lekuba Ntoane},
  \textbf{Lukman Enegi Ismaila\textsuperscript{18}},
  \textbf{Mahmoud Hossam\textsuperscript{19}},
  \textbf{Millicent Ochieng\textsuperscript{20}},
\\
  \textbf{Beyene Bedasa},
  \textbf{Cynthia Amol\textsuperscript{21}},
  \textbf{Mahlet Taye},
  \textbf{Mohamed Gele},
  \textbf{Abel Mulat},
\\
  \textbf{Dawit Shibabaw},
  \textbf{Irungu Mugo},
  \textbf{Kamau Wahome},
  \textbf{Nabil Badri},
  \textbf{Nozuko Twala},
\\
  \textbf{Thapelo Sindane},
  \textbf{Abdulrosheed Olalekan Fadipe},
  \textbf{Ahmad Mustapha Wali},
\\
  \textbf{Gideon Nakibinge},
  \textbf{Habeeb Balogun},
  \textbf{Kamorudeen Amuda},
  \textbf{Mustapha Lawal},
\\
  \textbf{Walelign Tewabe},
  \textbf{Agaba Witness},
  \textbf{Bolaji Toheeb},
  \textbf{Daniel Adediran},
\\
  \textbf{Everlyn Asiko Chimoto},
  \textbf{Fatima Abubakar},
  \textbf{Felistus Makumbe},
  \textbf{Girma Yohannis Bade\textsuperscript{22}},
\\
  \textbf{Ismael Kone},
  \textbf{Maha Jouini},
  \textbf{Nur Bala Rabiu\textsuperscript{23}},
  \textbf{Sa'ad Nasir Bashir\textsuperscript{24}},
  \textbf{Sagiru Wakili Musa},
\\
  \textbf{Salim Yahuza Gwarjo},
  \textbf{Samira Isimbi},
  \textbf{Teklay Birhane},
  \textbf{Xolani Ndlovu},
  \textbf{Hawa Ibrahim\textsuperscript{1}},
\\
  \textbf{Hope Mogale\textsuperscript{1}},
  \textbf{Abiodun Modupe\textsuperscript{1}},
  \textbf{Olaperi Okuboyejo\textsuperscript{1}},
  \textbf{Zainab Abdulrasaq\textsuperscript{1}},
\\
  \textbf{Neo Mokono\textsuperscript{1}},
  \textbf{Casper Muziri\textsuperscript{1}},
  \textbf{Anuoluwapo Aremu\textsuperscript{1}},
  \textbf{Andinda Bakainaga\textsuperscript{1}},
\\
  \textbf{Kayode Olaleye\textsuperscript{1}},
  \textbf{Marco Geral\textsuperscript{1}},
  \textbf{Seani Rananga\textsuperscript{1}},
  \textbf{Abubakar Auwal Khalid},
\\
  \textbf{Pedro Ortiz Suárez\textsuperscript{25}},
  \textbf{Luca Foppiano\textsuperscript{25}},
  \textbf{Vukosi Marivate\textsuperscript{1}}
\\[1mm]
  \footnotesize\textsuperscript{1}Data Science for Social Impact, University of Pretoria,
  \footnotesize\textsuperscript{2}University College London,
  \footnotesize\textsuperscript{3}Imperial College London,
\\
  \footnotesize\textsuperscript{4}University of Hamburg,
  \footnotesize\textsuperscript{5}HausaNLP,  Maryam Abacha American University of Nigeria,
  \footnotesize\textsuperscript{6}Macquarie University,
\\
  \footnotesize\textsuperscript{7}USIU-Africa,
  \footnotesize\textsuperscript{8}Harvard College,
  \footnotesize\textsuperscript{9}Trinity College Dublin,
  \footnotesize\textsuperscript{10}McPherson University,
  \footnotesize\textsuperscript{11}University of Ibadan,
\\
  \footnotesize\textsuperscript{12}Université Laval,
  \footnotesize\textsuperscript{13}Instituto Politécnico Nacional,
  \footnotesize\textsuperscript{14}University of Tübingen,
  \footnotesize\textsuperscript{15}University of Hull,
  \footnotesize\textsuperscript{16}Beihang University,
\\
  \footnotesize\textsuperscript{17}University of Pretoria,
  \footnotesize\textsuperscript{18}Johns Hopkins University,
  \footnotesize\textsuperscript{19}Independent,
  \footnotesize\textsuperscript{20}Microsoft,
  \footnotesize\textsuperscript{21}Maseno University,
\\
  \footnotesize\textsuperscript{22}Centro de Investigación La Computancion (CIC), Instituto Politécnico Nacional (IPN), Mexico City, Mexico,
\\
  \footnotesize\textsuperscript{23}Bayero University Kano,
  \footnotesize\textsuperscript{24}Linguistics Island,
  \footnotesize\textsuperscript{25}Common Crawl Foundation
}

\begin{document}
\maketitle

\begin{abstract}
Most African languages have little or no text in web corpora. Where there is text, the pages are few, spread over many small websites, and often mislabelled by the language identification (LID) models used to build general crawls. To address this, we invited speakers of African languages to provide the addresses of websites that publish in their languages. Sixty-seven contributors from 18 countries supplied 737 URLs, and Common Crawl used 686 of them as seeds, returning an index of 28.75M pages on the hosts that the seed hosts link to. After filtering on URL metadata, we labelled the fetched pages with two LID models, AfroLID and GlotLID, and the language recorded for the seed site, and kept 65,730 African-language documents (\africcseed). Of the seeded documents that survive deduplication, 99.1\% match no document in five public web corpora, but they are only 0.2\% of our tokens, and several of the rarer seeded languages gave no document at all. To reach a usable size, we combine \africcseed with the African portions of \fw, MADLAD-400, HPLT-v2, WURA and GlotCC-v1, and pass all six through one GlotLID re-check, one cleaner and one cross-source deduplication. The result, \africc,\footnote{Code: \url{https://github.com/dsfsi/africc}. Index: \url{https://huggingface.co/datasets/dsfsi/africc}. Classifier: \url{https://huggingface.co/dsfsi/africc-topic-classifier}.} holds 17.63B Gemma-4 tokens in 254 African languages and varieties, but it is heavily skewed: Afrikaans and Swahili hold nearly half of the tokens and the 203 long-tail languages 1.2\%. Our native-speaker review covers the first 622 documents, in nine languages. It finds the language label correct on 86.2\% of them, but reviewers would keep only 56.3\%. The label accuracy differs by source: 75.4\% for \fw, our largest source, against more than 92\% for MADLAD-400 and GlotCC-v1.
\end{abstract}

\section{Introduction}
\label{sec:intro}

African languages make up a small share of large web corpora \citep{joshi-etal-2020-state}, and what text they have in those corpora is often in the wrong language or not usable at all \citep{kreutzer-etal-2022-quality}.

Collecting African-language text poses two problems, discovery and labelling. Few hosts publish in African languages, and a web crawler cannot fetch pages from a host it does not know about. Even when a crawl does collect an African-language page, language identification (LID) tools often give it the wrong tag \citep{kreutzer-etal-2022-quality}. The African subsets of the large Common Crawl-derived corpora inherit both problems, and because each corpus cleans and labels text in its own way, their African portions cannot be compared or combined as they stand.

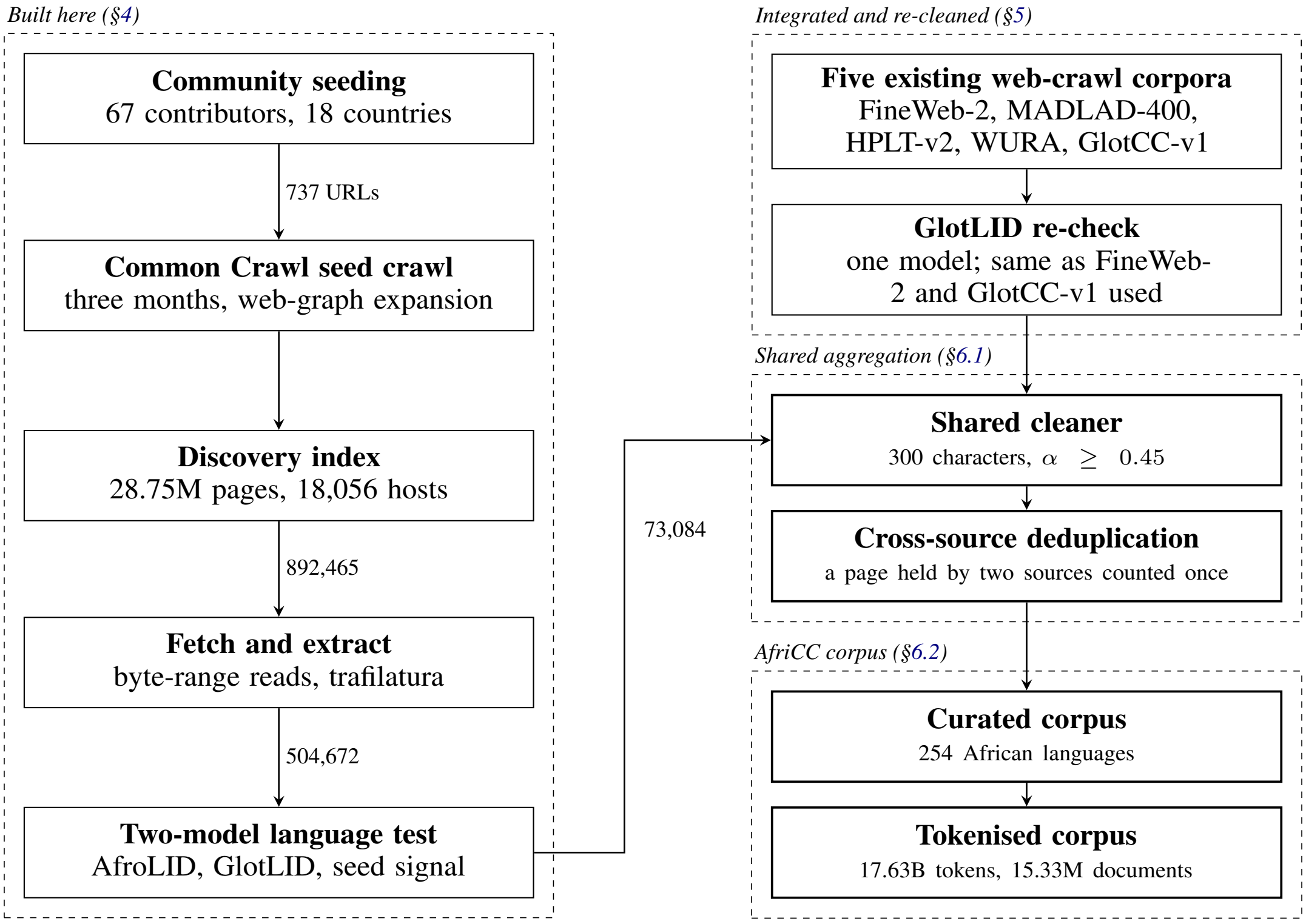
\begin{figure*}[t]
\centering
\begin{tikzpicture}[
  >=stealth,
  every node/.style={font=\footnotesize},
  box/.style={draw, line width=0.4pt, inner sep=4pt, align=center,
              text width=150pt, minimum height=28pt},
  agg/.style={draw, line width=0.7pt, inner sep=4pt, align=center,
              text width=150pt, minimum height=28pt},
  flow/.style={->, line width=0.5pt},
  tag/.style={font=\scriptsize, inner sep=2pt},
  head/.style={font=\scriptsize\itshape, anchor=south west, inner sep=0pt},
  grp/.style={draw, line width=0.3pt, dash pattern=on 2pt off 2pt, inner sep=6pt},
]

\def\L{0}
\def\R{232pt}

\node[box] (seed)  at (\L, 4pt)    {\textbf{Community seeding}\\67 contributors, 18 countries};
\node[box] (cc)    at (\L, -54pt)  {\textbf{Common Crawl seed crawl}\\three months, web-graph expansion};
\node[box] (index) at (\L, -113pt) {\textbf{Discovery index}\\28.75M pages, 18,056 hosts};
\node[box] (fetch) at (\L, -171pt) {\textbf{Fetch and extract}\\byte-range reads, trafilatura};
\node[box] (lid)   at (\L, -230pt) {\textbf{Two-model language test}\\AfroLID, GlotLID, seed signal};

\draw[flow] (seed)  -- (cc)    node[tag, midway, right] {737 URLs};
\draw[flow] (cc)    -- (index);
\draw[flow] (index) -- (fetch) node[tag, midway, right] {892,465};
\draw[flow] (fetch) -- (lid)   node[tag, midway, right] {504,672};

\node[box] (ext)     at (\R, 0)     {\textbf{Five existing web-crawl corpora}\\FineWeb-2, MADLAD-400, HPLT-v2, WURA, GlotCC-v1};
\node[box] (recheck) at (\R, -46pt) {\textbf{GlotLID re-check}\\one model; same as \fw{} and GlotCC-v1 used};
\draw[flow] (ext) -- (recheck);

\node[agg] (clean)  at (\R, -102pt) {\textbf{Shared cleaner}\\\scriptsize 300 characters, $\alpha \geq 0.45$};
\node[agg] (dedup)  at (\R, -138pt) {\textbf{Cross-source deduplication}\\\scriptsize a page held by two sources counted once};
\node[agg] (corpus) at (\R, -194pt) {\textbf{Curated corpus}\\\scriptsize 254 African languages};
\node[agg] (tok)    at (\R, -230pt) {\textbf{Tokenised corpus}\\\scriptsize 17.63B tokens, 15.33M documents};

\draw[flow] (recheck) -- (clean);
\draw[flow] (clean)   -- (dedup);
\draw[flow] (dedup)   -- (corpus);
\draw[flow] (corpus)  -- (tok);

\begin{scope}[on background layer]
  \node[grp, fit=(seed)(lid)]     (g1) {};
  \node[grp, fit=(ext)(recheck)]  (g2) {};
  \node[grp, fit=(clean)(dedup)]  (g3) {};
  \node[grp, fit=(corpus)(tok)]   (g4) {};
\end{scope}
\node[head] at ($(g1.north west)+(1pt,2pt)$) {Built here (\S\ref{sec:africc})};
\node[head] at ($(g2.north west)+(1pt,2pt)$) {Integrated and re-cleaned (\S\ref{sec:integrated})};
\node[head] at ($(g3.north west)+(1pt,2pt)$) {Shared aggregation (\S\ref{sec:cleaning})};
\node[head] at ($(g4.north west)+(1pt,2pt)$) {\africc corpus (\S\ref{sec:totals})};

\draw[flow] (lid.east) -- ++(28pt,0) |- (clean.west);
\node[tag, anchor=west] at ($(lid.east)+(32pt,100pt)$) {73,084};

\end{tikzpicture}
\caption{How \africc is built. Left: the seeding pilot. Speakers supply seed URLs, the Common Crawl Foundation crawls them and returns a discovery index, and we decide each page's language from two models plus the seed site's recorded language. Right: the African portions of five existing web-crawl corpora, re-checked with GlotLID alone. All six then run through one cleaner and one cross-source deduplication, exact and near-duplicate. Counts are documents; the pilot's 73,084 documents become 47,802 after deduplication, 0.2\% of the corpus's tokens. The number of pages at each stage of the extraction is in \Cref{tab:stages}.}
\label{fig:pipeline}
\end{figure*}

We approach discovery by asking the people who know where these pages are. In a community-seeding pilot, speakers told us which websites publish in their languages, Common Crawl crawled those sites as seeds, and we decided the language of each page from two LID models, GlotLID \citep{kargaran-etal-2023-glotlid} and AfroLID \citep{adebara-etal-2022-afrolid}, together with the language the contributor recorded for the site (\S\ref{sec:africc}). The resulting extraction, \africcseed, is the only source in this work with two-model labels, and almost all of what survives deduplication is absent from the large corpora. It is also small, 65,730 documents, and several of the rarer seeded languages gave nothing at all; we report its yield language by language.

Seeding on this scale cannot supply enough text to train on, so most of the volume has to come from the corpora that already exist, and for these the problem is labelling and comparability. We take the African portions of five web-crawl corpora, \fw, MADLAD-400, HPLT-v2, WURA and GlotCC-v1, re-check each document's language with GlotLID, pass them and \africcseed through one cleaner, and deduplicate across all six sources once, so that their African text can be counted and combined on one basis (\S\ref{sec:integrated}). In the combined corpus \africcseed is 0.2\% of the tokens. Native-speaker review of four of these corpora has reached 622 documents in nine languages, and finds the label correct on 86.2\% of them but would keep only 56.3\% (\S\ref{sec:review}).

Throughout, we require every source to be a web-crawl corpus. Wikipedia dumps and AfroLM \citep{dossou-etal-2022-afrolm}, a curated corpus, do not meet this requirement and are not taken as sources; together they hold about 659,000 documents and 271M tokens, about 1.5\% of the African text we tokenised. The requirement applies to sources, not documents, so Wikipedia pages still reach the corpus inside WURA and through Common Crawl's own crawl of Wikipedia (\S\ref{sec:seed-yield}).

Our contributions are:
\begin{itemize}
  \item A community-seeding pilot: the seed list, a written protocol for repeating it, and an account of what the seeds yielded, language by language.
  \item \africc, the African portions of six web-crawl sources, \africcseed among them, under one language re-check, one cleaner, and one deduplication, with the source of every document recorded, and per-source and per-language counts showing how skewed the result is.
  \item An audit of the labels: two-model agreement on \africcseed, the structure of the models' disagreements, and a statement of what the GlotLID re-check of the five integrated corpora can and cannot show.
\end{itemize}

We do not redistribute text: we will release \africc as document selection lists and URLs, together with the code that rebuilds the corpus. Appendix~\ref{app:repro} gives the settings and the exact model and data versions needed to reproduce it. \Cref{fig:pipeline} shows how the parts fit together.

\section{Related work}
\label{sec:related}

\paragraph{Multilingual web corpora.} Most large multilingual pretraining corpora are built from Common Crawl: CC-100 \citep{conneau-etal-2020-unsupervised,wenzek-etal-2020-ccnet}, mC4 \citep{xue-etal-2021-mt5}, OSCAR \citep{ortiz-suarez-etal-2019-asynchronous,abadji-etal-2022-towards}, MADLAD-400 \citep{kudugunta2023madlad}, GlotCC \citep{kargaran2024glotcc} and \fw \citep{penedo2024fineweb,penedo2025fineweb2}; Glot500-c \citep{imanigooghari-etal-2023-glot500} and the pretraining data of SERENGETI \citep{adebara-etal-2023-serengeti} reached several hundred languages, many of them African, and NLLB \citep{nllb2024scaling} trained LID for over 200 languages to mine monolingual web text for low-resource ones. Most of these corpora decide a document's language with a single LID model, so an LID error passes into the corpus uncorrected; MADLAD-400 alone audits the labelled result by hand afterwards, removing, renaming or re-filtering the languages that fail. For African languages, WURA \citep{oladipo-etal-2023-better} audited and cleaned the mC4 subsets for thirteen languages, then added focused crawls of African news sites and Wikipedia to reach 16 African languages, and showed that cleaner data gives better downstream models, while AfriBERTa \citep{ogueji-etal-2021-small} and AfroLM \citep{dossou-etal-2022-afrolm} showed that competitive models can be trained on small clean corpora.

\paragraph{Quality of web-scale corpora.} Assigning each document to a language rests on LID, and LID models are trained on clean curated text. \citet{caswell-etal-2020-language} showed that they fail on noisy web text, and \citet{kreutzer-etal-2022-quality} audited samples of 205 languages by hand and found 87 of them with under 50\% usable data and 15 with no in-language text at all; of the 83 corpora they flagged for mislabelling, at least 48 were entirely spurious. The problem remains with newer models. CommonLID \citep{suarez-etal-2026-commonlid} found that no model reaches 75\% macro-F1 across all its evaluation sets, which is why we label our own extraction with two models. Machine translation is a further problem. \citet{thompson-etal-2024-shocking} found that much of the web text in lower-resource languages is machine-translated, often from English and in many directions at once, and that such text is of lower quality. Our cleaner has no filter for it (\S\ref{sec:cleaning}).

\paragraph{Seeded and curated web collection.} Building a corpus from seeds is an old method. BootCaT \citep{baroni-bernardini-2004-bootcat} bootstrapped corpora from a handful of seed terms sent as search-engine queries, and An Cr\'ubad\'an \citep{scannell-2007-crubadan} built web corpora for a large number of under-resourced languages from seed texts and word lists, much of it with the help of speakers. IndicCorp \citep{kakwani-etal-2020-indicnlpsuite,doddapaneni-etal-2023-towards} took a related route for Indian languages, crawling curated lists of news sources. In our pilot the seeds go to the operator of a general crawl, which crawls them and follows their links, instead of to a search engine or a crawler of our own.

\paragraph{Participatory resource creation.} The problems described above fall hardest on languages that already have little presence on the web \citep{joshi-etal-2020-state}. \citet{nekoto-etal-2020-participatory} argued that this cannot be fixed by researchers alone and showed through Masakhane that speakers can lead the creation of resources for their own languages; MasakhaNEWS \citep{adelani-etal-2023-masakhanews} and AfriSenti \citep{muhammad-etal-2023-afrisenti} followed that model.

\africc differs from the corpora above mainly in processing six web-crawl sources in the same way, with ``African'' tested against a named registry and pivot allowlist.

\section{Community-seeded discovery}
\label{sec:community}

\subsection{Seed collection}

In 2025, we released a call asking speakers of African languages to share URLs where their language appears online, such as news sites, blogs, religious and government pages, and forums. The final collection holds 737 URLs covering 32 African languages and 18 countries, entered by 67 contributors (the languages are listed in Appendix~\ref{app:protocol}; per-country counts are in \Cref{tab:contributions}, Appendix~\ref{app:contributions}). The list is concentrated. Two contributors supplied more than 100 URLs each and one more than 50, so three people gave more than a third of the list; twelve gave between 10 and 49, and the other 52 provided fewer than 10. Several countries rely on one person, including 50 URLs from Niger and all 20 from Benin. Not every seed can yield African-language text: 52 URLs are Standard Arabic and 28 are English, which the pipeline treats as pivot languages (\S\ref{sec:lid}). These counts supersede the approximate figures given in an earlier public report on the project \citep{balasubramaniam-etal-2026-inclusion}.\footnote{Other communities can adapt the seeding protocol in Appendix~\ref{app:protocol} to collect URLs for further languages.}

\subsection{Integration into Common Crawl}
\label{sec:cc-integration}

We shared the list with the Common Crawl Foundation, which used the URLs as seeds to discover more African-language content over three months. Common Crawl took the 55,363 hosts that the seed hosts link to in its web graph for October to December 2025 and returned the records of those hosts in the \texttt{CC-MAIN-2025-51} crawl as a single file of 28,754,921 rows over 18,056 hosts on 15,561 registered domains, which we call the \emph{discovery index} (Appendix~\ref{app:detail}).

The discovery index holds the pages of the hosts that the seed hosts link to, so it is not a sample of the web, and most of those links go to large English-language sites. About 6M of its ${\sim}29$M rows are on the registered domains of the seeds, but some contributors cited global sites, and Wikipedia and Google alone account for about 3.5M of those rows (Appendix~\ref{app:detail}). After removing repeats and entries that are not links, 686 distinct URLs from the list served as seeds (Appendix~\ref{app:contributions}). About a third of them (219) are on 33 large global domains, including Wikipedia, YouTube, Facebook and Google. Common Crawl's language statistics show a rise in African-language pages after seeding, which cannot be attributed to the seeds (Appendix~\ref{app:detail}).

\section{\africcseed: targeted extraction}
\label{sec:africc}

\subsection{Selecting and fetching candidate pages}

The discovery index covers every host that the seed hosts link to, so a large part of it is not African content at all. Before fetching anything, we therefore test all 28,754,921 of its URLs on metadata alone, so that what we do fetch is text we have some reason to believe is African. A URL becomes a candidate if at least one host-level signal marks it African: a country-code top-level domain of an African country, such as \texttt{.ng} or \texttt{.ke}; an African language in the content-language tag that Common Crawl's own CLD2 detector assigned to the page; a subdomain naming an African language; or a host that a contributor seeded. That gives 892,465 candidate URLs on 2,413 websites. A further 365,472 URLs on 3,255 generic domains carry only a weaker domain-level language hint; we hold them as a separate validation set. Appendix~\ref{app:detail} gives the count for each signal.

The remaining 27,496,984 URLs, about 95.6\% of the discovery index, carry none of these signals, and we do not fetch them. Most are on large high-resource sites: by Common Crawl's CLD2 tag, English alone is more than half the index (\Cref{tab:discard}, Appendix~\ref{app:index-langs}). This reflects where the seed hosts link; it is not a measure of the share of African languages on the web. Because these signals are properties of hosts, a path-based African-language edition on a \texttt{.com} domain carries none of them unless it was seeded. CLD2, which supplies another of the signals, is itself a detector that mislabels African languages. Some African-language pages are therefore among the 27.5M we did not fetch, and we have not measured how many. The validation set was held out by design and not fetched in this run, so all 65,730 confirmed documents come from the candidates and we have no measured estimate of what the metadata filter misses.

We fetch the candidates by byte range from Common Crawl's WARC archives \citep{ccdownloader} and extract the text with trafilatura \citep{barbaresi-2021-trafilatura}.

\subsection{Deciding whether a page is African}
\label{sec:lid}

The metadata signals describe hosts, not pages, so the language of each page has to be decided from its text. We settle it with two models rather than one because LID is unreliable on web text \citep{kreutzer-etal-2022-quality} and no current model is dependable across all African languages \citep{suarez-etal-2026-commonlid}. The two models are the transformer AfroLID \citep{adebara-etal-2022-afrolid} and the fastText-based GlotLID \citep{joulin-etal-2017-bag,kargaran-etal-2023-glotlid}, and we run both over every extracted page. Among the languages they can return are the ones African sites use to reach a wider readership, which we call the pivot languages; the allow list contains \{\lang{eng}, \lang{fra}, \lang{por}, \lang{ara}, \lang{arb}\}. Where GlotLID returns a pivot with a probability of at least 0.5, we set the page aside as pivot text and do not test it for African. To decide whether any other label is African we resolve it against a registry of 2,255 language codes compiled from Glottolog \citep{glottolog52}; membership of that list is what this paper means by an African language. We then accept the page if one of three signals holds, taken in order:

\begin{enumerate}\itemsep0pt
  \item the two models agree on a label in the registry. We count them as agreeing when they return the same label or two close varieties (\S\ref{sec:lid-agreement}), and also when only one of them returns a label;
  \item GlotLID returns a non-pivot African language above a confidence threshold;
  \item AfroLID returns no label, GlotLID returns no confident label and its top label is not a pivot, and the page is on a seed site for which a contributor recorded an African language.
\end{enumerate}

We do not require the two models to agree, because they cover different language inventories and for the smallest languages only one of them returns a label at all. A consensus rule would discard the languages that are least represented elsewhere. Pivot pages never count as African, and we set aside any page with no African signal at all as undetermined. We split Arabic by variety, treating the macrolanguage code \lang{ara} and Modern Standard Arabic \lang{arb} as pivots while keeping the African dialects Egyptian \lang{arz}, Moroccan \lang{ary} and Tunisian \lang{aeb} as African.

We still record how each document qualified. One supported by at least two independent signals, whether both models or the seed language plus one model, is tagged \texttt{truly\_african}; one resting on a single signal is tagged \texttt{african}. Of the 65,730 confirmed African documents, 52,578 (80.0\%) carry the first tag and 13,152 (20.0\%) the second.

\subsection{Yield}
\label{sec:yield}

\Cref{tab:stages} in Appendix~\ref{app:detail} gives the number of pages left at each stage of the extraction. Of the 892,465 candidate URLs, 504,672 pages came through fetching, extraction, boilerplate filtering and deduplication as far as language classification, and 65,730 of those were confirmed African, holding 156.9~MB of cleaned text: a confirmation rate of about 7.4\% on candidates already filtered for African signals. The run did not record its pre-classification losses by cause. Replaying samples of the discovery index through the same extraction shows that the filters discard little African text: they drop one African page among 400 random ccTLD candidates and 7 among 450 seed-host pages (\Cref{tab:replay}, Appendix~\ref{app:detail}). Where a language yields little, the cause is usually the sites and not the filters: the seed hosts of Luo, Xhosa, Sesotho and Nigerian Pidgin mostly publish in English.

\subsection{What the seeds yielded}
\label{sec:seed-yield}

Seeding is meant to work in two ways, by having the seed sites themselves crawled and by following the links out of them. We count them separately. Of the 65,714 distinct URLs behind \africcseed, 25,347 are on a seed host and 40,367 on a host that a seed host links to. The most productive hosts are African-language editions of international sites, such as Global Voices in Malagasy (8,154 documents) and the Voice of America in Tigrinya (6,260). Several of the rarer seeded languages give nothing: Fon, Gungbe, Tshiluba, Acholi, Dioula, Wolaytta, Rutooro-Runyoro and Kikuyu have no \africcseed document (\Cref{tab:per-language-full}). None of their seed hosts is in the discovery index, apart from global sites such as Wikipedia, so the gap arises when the index is built, before any of our filters run. Only 87 of the 466 distinct seed hosts are in it at all, and \texttt{bbc.com} and the seeded African-language editions of RFI and Deutsche Welle are not (Appendix~\ref{app:detail}).

\paragraph{What the seeds add.} Not all 65,730 documents reach the combined corpus. Deduplication removes 145 exact copies and 23,927 near-copies, about a third of the seeded documents, leaving 41,658 (Appendix~\ref{app:detail}). Of those 41,658, 41,300 (99.1\%) match no document in the five integrated corpora on a hash of their first 600 characters. This figure is measured after the near-copies were removed, so it does not show that seeding mostly finds new text. The addition is also small, 0.2\% of the tokens in 26 languages, every one of which at least two of the integrated corpora also carry (per language in Appendix~\ref{app:detail}).

\section{The five integrated corpora}
\label{sec:integrated}

Our own extraction is far too small to train on, so the volume and most of the coverage come from existing corpora. \Cref{tab:persource} lists the five we integrate alongside \africcseed. The five do not decide language the same way, each using its own identifier, thresholds and cleaning, so only a test we apply ourselves makes them comparable. We therefore put every document from all five through the same two steps: re-confirm its language with GlotLID, then pass it through the shared cleaner of \S\ref{sec:cleaning}. This re-check makes the five consistent with each other; it is not an independent test of their labels. \fw and GlotCC-v1 were built with GlotLID, so for them the re-check largely repeats the original decision, and for MADLAD-400, HPLT-v2 and WURA it is still a single model, one that scores 68.6 F1 on web text \citep{suarez-etal-2026-commonlid}.

\fw is the largest of the five. It exposes 507 African-language configurations, each pairing an ISO language code with a script (e.g., \texttt{hau\_Latn}). We read every configuration and sample AfroLID as a cross-check. Of 10,525,235 documents processed, we retained 96.4\%; 477,859 of these, 4.7\%, are in languages outside the label set of the fixed GlotLID version we use, so GlotLID cannot check them and they rest on \fw's own label. The AfroLID cross-check agreed on 74 of 88 sampled documents (84\%), but the sample is too small to support any per-language statement; Appendix~\ref{app:detail} breaks both down. A per-language AfroLID pass over all five integrated corpora is the next audit we will run.

\paragraph{Not all of it is Common Crawl.} \africcseed, \fw, MADLAD-400 and GlotCC-v1 are built from Common Crawl alone. HPLT-v2 also draws on three Internet Archive crawls \citep{de-gibert-etal-2024-new}, and WURA adds its authors' focused crawls of African news sites and Wikipedia to an audit of mC4 \citep{oladipo-etal-2023-better}. Those two are 38.7\% of the main-track tokens (\Cref{tab:persource}), so the six sources share our re-check and cleaning but not a single original crawl.

\section{The combined corpus}
\label{sec:combined}

\subsection{Shared cleaning}
\label{sec:cleaning}

All six sources pass through one cleaner, so that ``kept'' means the same thing everywhere. We normalise whitespace and drop any document shorter than 300 characters. We then drop JavaScript, the text of error pages and any document whose alphabetic-character ratio falls below 45\%, which removes navigation menus, number tables and pages that are mostly punctuation. For the five integrated corpora we re-confirm the language with GlotLID before accepting the document. Last, we deduplicate across sources in two steps, both run with NeMo Curator \citep{nemo-curator}. Exact deduplication by content hash runs over all sources and all languages, so a page held by more than one source is counted once. Near-duplicate removal with MinHash and locality-sensitive hashing \citep{broder-1997-resemblance,lee-etal-2022-deduplicating} then runs within each language, combining all sources, but only for languages above a size threshold; the smaller languages are deduplicated exactly only. The threshold is 200~MiB of text per language; by their sizes after deduplication, 21 languages are above it, from Afrikaans down to Oromo (\lang{gaz}). Near-duplicates are matched on character 24-grams with 260 MinHash permutations in 20 bands of 13, which corresponds to a Jaccard similarity of about 0.79.

The boilerplate and alphabetic-ratio filters run before LID, so boilerplate never reaches the classifier; CommonLID found that boilerplate attracts inconsistent language labels (Appendix~\ref{app:lessons}). On text that the original corpora had already extracted with content-aware methods these two filters remove very little, and most of the reduction comes from deduplication: \fw alone falls from 10.1M to 6.5M documents. After deduplication little overlap remains between the sources; the largest pair, \fw and HPLT-v2, still share the opening 600 characters of 142,295 documents, about 4.5\% of HPLT-v2 (\Cref{tab:overlap}, Appendix~\ref{app:detail}).

\subsection{Tokenisation and totals}
\label{sec:totals}

Token counts depend on the tokeniser, so we fix one and report every figure in its units. We use the Gemma-4 tokeniser \citep{gemmateam2026gemma4}: in our own fertility measurements over 40 African languages it was the most efficient of the four we tried and the only one under 3.2 tokens per word on both Amharic and Tigrinya (\Cref{tab:fertility}, Appendix~\ref{app:detail}). Another tokeniser would give different totals for the same cleaned text.

Tokenised this way, the corpus holds 17,625,438,574 tokens over 15,325,301 documents, in three tracks. The first two together form the main track of 51 languages. The main web track holds 48 languages, with 16,902,975,799 tokens and 14,329,197 documents. The three Arabic dialects form the Arabic-dialect track, with 510,607,426 tokens over 895,418 documents of Darija, Masri and Tunisian Arabic (\lang{ary} 482.3M, \lang{arz} 28.0M, \lang{aeb} 0.33M). We report them apart because the tokeniser is applied to them in a separate pass. This track rests on GlotLID alone, since AfroLID abstains on the Arabic dialects, and telling Standard Arabic from the dialects is itself an uncertain LID decision, so its labels are weaker than those of the main track. The long-tail track adds 211,855,349 tokens over 100,686 documents for the remaining 203 languages (\S\ref{sec:coverage}), so that every one of the 254 covered languages is tokenised; \Cref{tab:persource} gives the per-source split. A separate track of 363,504 documents of African-published text in the pivot languages is counted in none of these totals (Appendix~\ref{app:detail}).

\begin{table}[htbp]
\centering\setlength{\tabcolsep}{4pt}
\resizebox{\columnwidth}{!}{%
\begin{tabular}{lrrrr}
\toprule
Source & Documents & Tokens & Share & Langs \\
\midrule
\fw & 6,488,101 & 6,475,663,857 & 37.2\% & 46 \\
MADLAD-400 & 2,388,436 & 3,747,820,737 & 21.5\% & 77 \\
HPLT-v2 & 2,992,194 & 3,442,888,141 & 19.8\% & 48 \\
WURA & 3,042,989 & 3,303,406,642 & 19.0\% & 19 \\
GlotCC-v1 & 271,232 & 411,749,564 & 2.4\% & 234 \\
\africcseed & 41,663 & 32,054,284 & 0.2\% & 26 \\
\midrule
\textbf{Total} & \textbf{15,224,615} & \textbf{17,413,583,225} & 100\% & 254 \\
\bottomrule
\end{tabular}}
\caption{Per-source documents and tokens over the 51 main-track languages. Counts are exact, from one pass over the tokenised corpus, and span the main web and Arabic-dialect tracks, which is why \fw, WURA and GlotCC-v1 exceed their main-web-track document counts; the 203 long-tail languages are tokenised separately (\S\ref{sec:coverage}). \emph{Langs} is the number of the 254 languages for which the source contributes at least one document to the combined corpus.}
\label{tab:persource}
\end{table}

\section{Corpus statistics}
\label{sec:stats}

\subsection{Language coverage}
\label{sec:coverage}
Two different counts of ``languages'' run through this paper. \emph{LID-confirmed} languages are those for which a source's own extraction confirmed documents: 314 distinct languages across the 320 \fw configurations that retain anything, and 316 across \africcseed and \fw together, the two sources whose per-language confirmed counts we report (Appendix~\ref{app:percounts}). \emph{Languages in the combined corpus} is the narrower count and the one we use elsewhere: those that contribute at least one document to the combined corpus after the African-registry check and cross-source deduplication. By that measure the corpus covers \textbf{254 African languages and language varieties}, counted by ISO 639-3 code, so that a macrolanguage and one of its varieties count separately where both occur.\footnote{Two more languages have text in our tokenised set, Oro (\lang{orx}) from AfroLM and Ghanaian Pidgin (\lang{gpe}) from Wikipedia, but no web-crawl source carries them, so, like the rest of the Wikipedia and AfroLM text (\S\ref{sec:intro}), they are not counted.} The per-source counts in \Cref{tab:persource} are made the same way. Between the two counts stand the African-registry check, the 300-character tokenisation floor and deduplication against the other sources. For \fw, 46 of the 314 LID-confirmed languages remain; the run did not log how many each step removes. The registry counts every language Glottolog places in Africa, including liturgical and historical ones, so Coptic (\lang{cop}) is in the corpus; users who want living languages only should drop it.

Coverage is steeply long-tailed (\Cref{fig:longtail}, Appendix~\ref{app:coverage}): the 51 main-track languages hold 98.8\% of the tokens and the other 203 hold 1.2\%. Afrikaans alone is 33.9\% of the tokens and Swahili, counted under both the codes it arrives with, a further 15.8\%, so nearly half of the corpus is two languages. We report the 203 apart, as a coverage track of 211,855,349 tokens over 100,686 documents, because a language with a few hundred thousand tokens is covered but has too little text to train on. Most of the tail is reached through GlotCC-v1 alone: the most frequent languages are carried by all six sources, the tail usually by one (Appendix~\ref{app:coverage}).

\subsection{LID agreement}
\label{sec:lid-agreement}
The only independent label check we can report is two-model agreement on our own extraction. We compute it per language directly from the saved per-document predictions, with no model re-run, and roll it up by family. We report two versions. Strict agreement requires the two models to return the same code. The relaxed version also counts a macrolanguage and its member, such as \lang{plt}/\lang{mlg}, and close-language pairs such as \lang{zul}/\lang{xho} and \lang{run}/\lang{kin}. Zulu and Xhosa, like Kirundi and Kinyarwanda, are distinct languages with their own written standards, so a split between them is a real labelling error, and the strict figure is our main measure. Pivot text is excluded, and the Arabic dialects are reported as not applicable because AfroLID abstains on them by design.

On \africcseed the two models return the same code for 48,436 documents, 73.7\% of all 65,730. The relaxed figure is 88.3\% of the 64,454 documents where both returned a label; the difference is mostly disagreement between close languages. For \fw, GlotLID re-confirmation runs at about 100\%, which says little, since that re-confirmation is the acceptance test; its only independent check is the 88-document AfroLID sample (\S\ref{sec:integrated}).

\begin{figure}[t]
\centering
\includegraphics{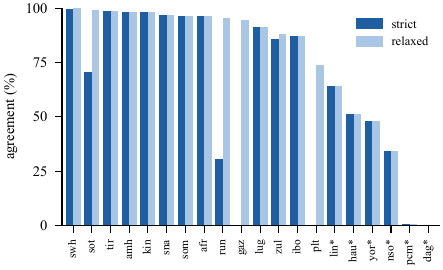}
\caption{Strict (dark) and relaxed (light) two-model agreement, AfroLID against GlotLID, per language, for the languages with at least 200 \africcseed documents. An asterisk marks the languages whose relaxed agreement is below 70\%. \lang{dag} sits at zero because AfroLID does not cover it.}
\label{fig:agreement}
\end{figure}

Per language, agreement splits sharply, as \Cref{fig:agreement} shows. Strict agreement is above 90\% for Swahili, Tigrinya, Kinyarwanda, Amharic, Shona, Somali, Afrikaans and Luganda. The relaxed measure lifts Kirundi from 31\% to 96\% and Southern Sotho from 71\% to 99\%, and lifts Malagasy and Oromo, which are at zero on the strict measure because the two models use different codes for them (\lang{plt}/\lang{mlg}, \lang{gaz}/\lang{orm}), to 74\% and 95\%.

 At the other end, agreement falls below 50\% for Northern Sotho, Yoruba, Nigerian Pidgin and Kabyle, and to zero for Dagbani, which AfroLID does not cover. For Northern Sotho most of it is one confusion: 1,321 of its 2,106 documents are read as Tswana (\Cref{tab:confusion-full}). Kabyle has only 31 documents. That leaves Hausa (51\%, 1,885 documents), Lingala (64\%, 1,609), Yoruba (48\%, 357) and Nigerian Pidgin (1\%, 613), for which we have no explanation yet; we have not yet read their disagreeing documents.

Appendix~\ref{app:lid} breaks the disagreements down by family and by confused pair. Mossi, Luba-Kasai, Tamasheq and Umbundu have no AfroLID coverage at all and can only be checked by native speakers. Because \africcseed is not reviewed (\S\ref{sec:review}), its labels for the languages marked in \Cref{fig:agreement} should be used with care.

\subsection{Human review}
\label{sec:review}

The agreement reported in \S\ref{sec:lid-agreement} compares two models with each other and cannot show whether either is correct; for that we rely on native-speaker review. The review draws its sample from GlotCC-v1, HPLT-v2, \fw and MADLAD-400, the four sources whose licences allow us to show their text to reviewers. WURA is left out because its licence does not allow redistribution for annotation. \africcseed is left out too: we fetched its pages ourselves, with no filtering for personal data, and showing them to reviewers would raise privacy and ethical concerns that we cannot yet address. Its labels therefore rest on the two-model test of \S\ref{sec:lid-agreement}, and the review checks its languages only as they appear in the other sources.

The sample drawn is 11,672 documents over 259 languages and varieties. Of these, 622 in nine languages have been annotated so far, each by one reviewer, and seven languages reach the thirty documents we set as the minimum for reporting a rate (Appendix~\ref{app:review}). Language confirmation over all 622 is 86.2\% (95\% Wilson interval 83--89); counting a related variety filed under the wrong code as correct raises it to 89.4\% (87--92). Per language it runs from Yoruba at 99.0\% (95--100), Gun at 98.5\% (92--100) and Swahili at 97.0\% (92--99), through Luo at 89.0\% (81--94) and Hausa at 88.0\% (80--93), down to Tunisian Arabic at 70.0\% (52--83) and Nigerian Pidgin at 64.0\% (54--73). Tunisian Arabic shows why we report the relaxed figure: 96.7\% of its documents are in the right cluster under another code. Nigerian Pidgin has no such excuse. Its 64.0\% is the lowest rate we have, and the two-model agreement of \S\ref{sec:lid-agreement} also put it last.

The sources differ more than most of these languages do. MADLAD-400 is correct on 93.5\% (89--96) and GlotCC-v1 on 92.7\% (88--96), but \fw on only 75.4\% (70--80), and those intervals do not overlap. \fw supplies 37\% of our tokens, so the largest of our sources is the least reliable of the three we have enough review to judge.

Reviewers judge more than the label, and those judgments are harsher. They would keep 56.3\% of what they read, reject 27.4\% and call 16.3\% borderline. Diacritics are stripped or wrong in 26.9\%, 21.8\% read as machine-translated, a contaminant our pipeline does not detect, and 52.6\% arrived as clean body text, the rest carrying boilerplate, merged junk or truncation. Mean fluency is 3.89 on five points. An automatic content profile is in Appendix~\ref{app:profile}; it supports no conclusion about content. Annotation continues.

\section{Conclusion}

We invited speakers of African languages to provide the addresses of websites that publish in their languages, and gave these URLs to Common Crawl as seeds. The pilot gave only 0.2\% of the tokens, but it taught us three things about seeding a general crawl. First, the most productive hosts were African-language editions of international sites and of Wikipedia, so a seed list should name such editions directly and not only the parent site. Second, the language a contributor records for a site is a weak label: most of the pages for which it was the only evidence are in English, so we do not accept a page on that evidence when GlotLID's top label is a pivot language. Third, the rarer seeded languages gave no document because none of the sites seeded for them, apart from global ones such as Wikipedia, reached the discovery index, so a seed list does not by itself ensure that a site is crawled.

Because the seeded text is small, most of \africc comes from five public web-crawl corpora, which we re-check, clean and deduplicate together with \africcseed so that their African text can be counted and combined on one basis. The result is large but uneven: 17.63B tokens in 254 African languages and varieties, nearly half of them Afrikaans and Swahili, with the 203 long-tail languages sharing only 1.2\%.

On labels, the two models give the same code to nearly three quarters of \africcseed. Agreement is high for most of the larger languages and low for a few, whose \africcseed labels should be used with care, while the integrated corpora, which hold 99.8\% of the tokens, have a single-model check only. The six sources overlap little with each other, and almost none of the seeded text is in the other five. Our native-speaker review of the first 622 documents finds the label correct on 86.2\% of them, but reviewers would keep only 56.3\%. \fw, our largest source, is the weakest on both counts. The next version will extend the review beyond nine languages and add a second LID model over all sources and a downstream evaluation.

\section*{Limitations}

\textbf{Human validation covers nine languages, downstream validation none.} Native-speaker review has reached 622 documents in nine of the 254 languages, seven of them with enough reviewed documents to report a rate (\S\ref{sec:review}). Everything else rests on model evidence alone: two-model agreement for \africcseed, which will not itself be reviewed because its pages may contain personal data, and a single model for the integrated corpora, which hold 99.8\% of the tokens. No model has been trained on the corpus either, so we cannot show, as WURA did \citep{oladipo-etal-2023-better}, that our re-checking and cleaning give better downstream models than the sources as they were.

\textbf{The integrated corpora are checked by one model.} 99.8\% of the tokens come from the five integrated corpora, which we re-checked with GlotLID alone, the model \fw and GlotCC-v1 were built with (\S\ref{sec:integrated}). Their labels are therefore only as reliable as GlotLID is on web text.

\textbf{The seeding pilot is small.} \africcseed is 0.2\% of the tokens and several seeded languages yield nothing. What survives deduplication is almost all absent from the other five sources, but about a third of the distinct seeded documents were removed as near-copies before that count was made (\S\ref{sec:seed-yield}). The seed list reflects who we reached: 18 countries and 32 language varieties, with Nigeria giving 210 of the 737 URLs and three contributors giving more than a third of the URLs.

\textbf{LID coverage gaps.} Some African languages are outside AfroLID's label set, among them Mossi, Luba-Kasai, Tamasheq and Umbundu, and AfroLID abstains on the Arabic dialects. Those documents rest on GlotLID alone, and native-speaker review is the only check available.

\textbf{A light cleaner.} The cleaner has no machine-translation detector, no adult-content filter and no cap on any one site's share, and it removes near-duplicates only in the larger languages (\S\ref{sec:cleaning}). Machine-translated pages remain, and so do near-duplicates in the smaller languages.

\textbf{The sources are not all Common Crawl.} HPLT-v2 also draws on Internet Archive crawls and WURA mixes mC4 with its authors' own crawls and with Wikipedia (\S\ref{sec:integrated}). Those two are 38.7\% of the main-track tokens, and neither records, for each document, which crawl it came from, so a reader wanting Common Crawl text alone should drop both.

\textbf{Skew.} Afrikaans and Swahili hold nearly half of the tokens, and 203 of the 254 languages hold 1.2\% between them. Most of those 203 are too small to train on, and the total token count should not be read as 254 languages' worth of usable text.

\textbf{Non-African text.} Pivot-language text is held in a separate track by design and must be excluded for African-only use.

\section*{Ethics Statement}

\textbf{Consent and authorship.} Contributors gave URLs voluntarily through an open call that stated the incentive: representation of their language and co-authorship of the publications that describe the resource, with no minimum number of URLs and no payment. Every contributor recorded in the workbooks is offered authorship. Supplying sources for a new dataset is a contribution to it, but to meet the usual standard for authorship each contributor who accepts is also asked to read the final paper and approve it, and anyone who does not is thanked in the acknowledgements instead. One contributor to the Ethiopia workbook supplied a URL but no full name or contact and so could not be listed; we thank them in the acknowledgements. The workbooks record contributor names, which we will publish only as aggregate per-country and per-language counts.

\textbf{What we will release, and what we will not.} We will not redistribute text. What we will release is a per-document index: for each kept document, its URL and Common Crawl pointer, the WARC filename with the byte offset and length, the crawl id, and the label each model returned. With that index will go the code that turns it back into the corpus, the byte-range fetcher, the language test, the shared cleaner and the deduplication pass, so that a user can rebuild the corpus by running our code against Common Crawl's own downloader \citep{ccdownloader}. The five integrated corpora are already public at their original hosts, so for those we will release selection lists instead of WARC pointers, recording which documents we kept and under which label, at a fixed Hugging Face revision of each source. None of the five keeps an upstream identifier through our processing, so the list identifies each kept document by a hash of its text. To apply it, a user streams the African-language configurations of the source at the pinned revision, hashes each document, and keeps the ones the list names. The lists record the selection before cross-source deduplication, so they name more documents than \Cref{tab:persource} reports: WURA, which carries the most internal duplication, lists 5.87M documents against the 3.04M it contributes to the corpus. Reproducing the reported totals needs the deduplication of \S\ref{sec:cleaning} as well. When annotation is complete, the human annotations will be released keyed the same way, so that each annotation can be joined to the list its document came from. The datacard \citep{gebru2021datasheets,bender-friedman-2018-data} and the statistics in this paper will be released with them.

\textbf{Safety flags in the reviewed sample.} Reviewers answer a safety question on every document. It was answered for 587 of the 622 annotated so far, and 459 of those carry no flag. The other 128 carry 138 flags between them, eight documents carrying more than one: 97 personal data, 14 other, 13 hate or harassment, 12 sexually explicit, and 2 child sexual abuse material, which our schema treats as a hard stop. Every flagged document is held out of the release. Both hard-stop documents come from \fw and not from our own crawl, and we do not give their identifiers here. Personal data is the flag that matters most at scale, on 97 of the 587, and it is why the \africcseed pages, which we fetched ourselves and did not filter for personal data, are not shown to reviewers (\S\ref{sec:review}).

\textbf{Licensing.} Because we release pointers and no text, the licensing is simple: each source stays under its own terms and is obtained from its own publisher, and we redistribute no one's content. The \texttt{africc} code will be released under Apache-2.0, and the URL list, the selection files and the human annotations under CC~BY~4.0.

\textbf{Personal information.} Because we will distribute no text, the release will add no personal data beyond what is already public on the open web and in the sources themselves. We do no targeted extraction of personal data. A takedown request will be handled by removing the affected entries from the released lists, after which the corresponding documents no longer appear in any rebuild.

\section*{Acknowledgements}
We thank the Common Crawl Foundation for committing crawl resources to the seed list over three months, and the Masakhane community for circulating the call. One contributor to the Ethiopia workbook, who provided a single URL but no full name or contact, could not be listed as an author, so we thank them here.

\bibliography{references}

\appendix

\section{Code, data and settings}
\label{app:repro}

Everything needed to rebuild the corpus will be released in one public \africc repository: the seed list, the URL list of the kept \africcseed documents, the metadata filter over the discovery index, the byte-range fetch and extraction, the two-model language test, the shared cleaner, the tokenisation and cross-source deduplication, and the analysis code that produces every table in this paper. The repository will also carry the seed list with per-country and per-language counts, the document selection for the five integrated corpora, the per-language coverage and agreement tables as CSVs, the sampling and annotation plan behind \S\ref{sec:review}, and the datacard. The corpus will be rebuilt from these, not downloaded as text, for the reasons in the Ethics Statement. Each figure in the paper is written out by the step that computes it, so re-running that step will regenerate it.

The code is public at \url{https://github.com/dsfsi/africc}, the WARC-pointer index as a gated dataset at \url{https://huggingface.co/datasets/dsfsi/africc}, and the topic classifier at \url{https://huggingface.co/dsfsi/africc-topic-classifier}.

\paragraph{Rebuilding the corpus.} The repository will ship an installable \texttt{africc} package with one command per stage, so a rebuild is three steps: fetch the pages behind the released URL list, decide and clean, then optionally tokenise.

\begin{quote}\small
\begin{verbatim}
pip install "africc[all]"

africc populate \
  --urls africc-urls.parquet \
  -o ./raw --workers 16 --resume

africc extract -i ./raw -o ./corpus \
  --lid afrolid:UBC-NLP/afrolid_1.5@34d2292 \
  --lid glotlid:cis-lmu/glotlid@85cd671 \
  --accept any-african \
  --pivots eng,fra,por,ara,arb \
  --seed-languages africc-seeds.csv \
  --clean --min-chars 300 \
  --alpha-ratio 0.45 \
  --dedup content-hash

africc tokenise -i ./corpus -o ./tokens \
  --tokeniser google/gemma-4-E2B
\end{verbatim}
\end{quote}

\texttt{populate} reads only the byte ranges each record needs and honours \texttt{Retry-After}, so a rebuild is polite to the Common Crawl servers and resumes after an interruption. \texttt{extract} runs the language test and the cleaner in one pass; \texttt{--clean} can be dropped to pass the raw HTML through untouched, and \texttt{--sources} filters the index by source. \texttt{--seed-languages} supplies the seed list that the third acceptance signal of \S\ref{sec:lid} needs; without it that signal is skipped and the documents resting on it alone are not reproduced.

The language test is not fixed to the model revisions we used. \texttt{--lid} takes a Hugging Face model id fixed to a commit with \texttt{@}, so another AfroLID or GlotLID revision can be substituted and the corpus rebuilt under it; the acceptance rule itself expects these two models by name. Because what we release is a URL list and not fixed text, a different language test applied to the same pages yields a different corpus.

\paragraph{Settings that change what the corpus contains.} Minimum document length 300 characters; alphabetic-ratio floor 0.45; pivot allowlist \{\lang{eng}, \lang{fra}, \lang{por}, \lang{ara}, \lang{arb}\}; topic minimum confidence 0.5; reference tokeniser \texttt{google/gemma-4-E2B}.

\paragraph{Versions used for this run.} Common Crawl snapshot \texttt{CC-MAIN-2025-51}, with the discovery index built from the \texttt{cc-main-2025-oct-nov-dec} host-level web graph. AfroLID \texttt{UBC-NLP/afrolid\_1.5} at commit \texttt{34d2292} under transformers 5.9.0; GlotLID \texttt{cis-lmu/glotlid} at commit \texttt{85cd671} under fasttext-wheel 0.9.2; trafilatura 2.0.0; datasets 4.8.5; topic-classifier base \texttt{Davlan/afro-xlmr-base}. We fix the LID models to a commit because a model repository can change under a fixed name: three commits to the GlotLID repository in November 2026, after this corpus was built, added GlotLID v4 and repointed the default model file from v3 to v4. A re-run that takes the current default would therefore not reproduce these labels. The five integrated corpora are fixed to the Hugging Face revision each repository carried on 6 December 2026. These fixed versions tie the corpus to a definite version going forward; they do not certify byte-identity with the snapshot we read, so a rebuild should record the revision it resolves for each source.

\section{Extraction and integration detail}
\label{app:detail}

This appendix gives the counts and the implementation detail left out of \S\ref{sec:cc-integration} to \S\ref{sec:totals}.

\paragraph{Building the discovery index.} Common Crawl took the \texttt{cc-main-2025-oct-nov-dec} host-level web graph, collected the hosts linked from every host in the seed list, intersected the resulting hosts with the URL index of the \texttt{CC-MAIN-2025-51} crawl, and compiled the matching records into a single Parquet file of about 2.4~GiB.

\paragraph{What sits on the seed domains.} About 6M of the discovery index's ${\sim}29$M rows are on the seed domains themselves, but most of those sit on a few large global sites that contributors cited, Wikipedia and Google alone accounting for about 3.5M. That figure describes the shape of the index, not a count of African pages reached from the seeds.

\paragraph{Seed hosts in the discovery index.} The discovery index holds 28,754,921 rows from the single crawl \texttt{CC-MAIN-2025-51}, all of them HTTP 200 captures; 28,472,518 URLs are distinct, and about 3.4\% of the rows are not HTML, mostly PDF files and feeds. Of the 466 distinct hosts in the seed list, 87 have at least one row. For the seeded languages without an \africcseed document, the hosts present are en.wikipedia.org and arxiv.org for Fon; meta.wikimedia.org, simple.wikipedia.org, web.archive.org, files.eric.ed.gov and omniglot.com for Gungbe; and huggingface.co for Rutooro-Runyoro. No seed host of Acholi, Dioula, Kikuyu, Tshiluba or Wolaytta has a row. Among the international broadcasters, \texttt{bbc.com} and \texttt{trtafrika.com} have no row; RFI appears only as www1.rfi.fr and webdoc.rfi.fr (58 rows) and Deutsche Welle only as amp.dw.com (145 rows), and none of these rows is in the seeded Hausa, Swahili or Amharic editions. Other seeded editions are present, among them amharic.voanews.com (14,683 rows), tigrigna.voanews.com (8,762) and hausa.cri.cn (179), and some editions that no contributor seeded entered through the web graph, such as mg.globalvoices.org (9,471 rows).

\paragraph{Replay of the extraction on samples.} The run did not record why pages stop before classification, so we replayed samples of the discovery index through the extraction code (\Cref{tab:replay}). Across the 450 pages from seed hosts, the 300-character floor and the boilerplate filter drop 46 pages, of which 7 are African: three short Amharic pages of 122 to 290 characters, two Swahili pages, one Yoruba page and one Oromo page that the boilerplate filter wrongly caught. The large drops for Igbo (18 of 30) and Sesotho (12 of 30) are short pages that neither model labels as African. No fetch failed in the replay, which used 8 parallel requests against the 24 of the original run.

\begin{table}[t]
\centering
\small
\setlength{\tabcolsep}{3pt}
\resizebox{\columnwidth}{!}{%
\begin{tabular}{lrrrrrrrr}
\toprule
Sample & $n$ & Non-HTML & Empty & ${<}300$ (Afr.) & Boiler. (Afr.) & African & Pivot & Other \\
\midrule
Random ccTLD & 400 & 3 & 7 & 41 (1) & 10 (0) & 21 & 269 & 49 \\
\midrule
Amharic & 30 & 0 & 0 & 6 (3) & 0 & 18 & 6 & 0 \\
Hausa & 30 & 0 & 1 & 1 (0) & 0 & 3 & 21 & 4 \\
Igbo & 30 & 0 & 0 & 18 (0) & 0 & 0 & 12 & 0 \\
Lingala & 30 & 0 & 0 & 0 & 0 & 18 & 3 & 9 \\
Luo & 30 & 0 & 0 & 1 (0) & 0 & 0 & 29 & 0 \\
Nigerian Pidgin & 30 & 0 & 0 & 1 (0) & 0 & 0 & 18 & 11 \\
Northern Sotho & 30 & 0 & 0 & 0 & 0 & 19 & 11 & 0 \\
Oromo & 30 & 1 & 0 & 0 & 1 (1) & 17 & 11 & 0 \\
Sesotho & 30 & 0 & 0 & 12 (0) & 0 & 0 & 18 & 0 \\
Somali & 30 & 0 & 0 & 0 & 0 & 24 & 6 & 0 \\
Swahili & 30 & 0 & 0 & 3 (1) & 1 (1) & 14 & 10 & 2 \\
Tigrinya & 30 & 0 & 0 & 0 & 0 & 26 & 4 & 0 \\
Xhosa & 30 & 1 & 0 & 1 (0) & 0 & 0 & 28 & 0 \\
Yoruba & 30 & 2 & 0 & 1 (1) & 0 & 27 & 0 & 0 \\
Zulu & 30 & 0 & 0 & 0 & 0 & 22 & 8 & 0 \\
\midrule
Seed hosts, all & 450 & 4 & 1 & 44 (5) & 2 (2) & 188 & 185 & 26 \\
\bottomrule
\end{tabular}}
\caption{Replay of sampled discovery-index pages through the \africcseed extraction: the same fetcher, text extractor, filters, models and acceptance rule, without the seed-language fallback. The first row is a random sample of the ccTLD candidates; each language row is a random sample of 30 pages on that language's seed hosts, global hosts excluded. Each page is counted at the step where it stops. Numbers in brackets are the dropped pages that AfroLID or GlotLID labels as an African language. ``African'' means any African language, not necessarily the seeded one; ``Other'' is non-African or undetermined. Deduplication is not replayed. The language samples are not fixed row for row, so a repeat draws different pages.}
\label{tab:replay}
\end{table}

\paragraph{The metadata filter, by signal.} Of the 28,754,921 URLs in the discovery index, a country-code top-level domain of an African country marks 653,377; an African language in Common Crawl's CLD2 content-language tag marks 168,962; a subdomain naming an African language marks 141,370; and a contributor-seeded host marks 105,252. The signals overlap, so these add up to 1,068,961 against 892,465 candidate URLs on 2,413 websites. A further 365,472 URLs on 3,255 generic domains carry only the weaker content-language hint and form the validation set, which this run held out and did not fetch; the candidates and the validation set together are $892{,}465 + 365{,}472 = 1{,}257{,}937$ URLs.

\paragraph{Fetching and extraction.} We request only the byte range of each WARC record, not whole archives \citep{ccdownloader}, and honour \texttt{Retry-After} with backoff. Trafilatura \citep{barbaresi-2021-trafilatura} runs in the main thread: running lxml and trafilatura concurrently across worker threads crashed the process with a native double-free.

\paragraph{Common Crawl's language statistics.} Common Crawl's public per-crawl language statistics \citep{ccstats} show more than 343,000 more African-language pages in the January 2026 crawl than in the crawl before it, about 18\%. We give this as context only and not as an estimate of what the seeds achieved. Crawl-to-crawl counts also move with the size of the crawl, the scheduling of hosts and the crawl's own CLD2 tagging, and we cannot separate the part due to the seeds.

\begin{table}[htbp]
\centering\small
\begin{tabular}{lr}
\toprule
Stage & Count \\
\midrule
Candidate URLs & 892,465 \\
Lost before classification & 387,793 \\
Reached classification & 504,672 \\
\;\;Allowed pivots (eng/fra/por/ara) & 370,351 \\
\;\;Non-African & 35,000 \\
\;\;Undetermined & 33,591 \\
\midrule
\textbf{Confirmed African} & \textbf{65,730} \\
\bottomrule
\end{tabular}
\caption{Pages remaining at each stage of the \africcseed extraction, counted from the output of the extraction run. ``Lost before classification'' is fetch failures (incl.\ HTTP 403), non-HTML content (PDFs, feeds), empty extractions, boilerplate and duplicates. Per-cause counts were not recorded for this run, so the row is derived: $892{,}465 - (65{,}730 + 370{,}351 + 35{,}000 + 33{,}591) = 387{,}793$. The 65,730 documents are on 65,714 distinct URLs.}
\label{tab:stages}
\end{table}

\paragraph{Signals and hosts behind \africcseed.} By the signal that made them candidates, 26,855 documents entered on an African-language subdomain, 15,151 on a CLD2 tag, 13,100 on a country-code domain and 10,624 on a seed site. Wikipedia is also a large contributor: its hosts give 14,370 documents, including 2,025 of the 2,106 Northern Sotho documents, which are on 2,105 distinct URLs. None of those Northern Sotho documents survives into the combined corpus, where the language comes from GlotCC-v1, HPLT-v2 and MADLAD-400.

\paragraph{African-published pivot text.}\label{sec:pivot} The extraction of \S\ref{sec:africc} fetches every page on a host that the metadata filter marks as African, not only the African-language ones. A Nigerian newspaper's English report and a Senegalese site's French article are African content written in a pivot language, and we keep them as a separate track of 363,504 documents and 239.1M tokens, counted in none of the totals of \S\ref{sec:totals} (\Cref{tab:pivot}). The Common Crawl index records no publisher location, so the host is the only evidence that this English or French is African. Counts are exact, after 6,847 duplicates were removed by a hash of the text.

\paragraph{Masri.} Egyptian Arabic (\lang{arz}) comes from WURA alone and gives few tokens for its size in text, because WURA's Masri is mostly short snippets: of its 1,455,662 documents, 1,286,224 (88.4\%) fall below the 300-character floor, leaving 169,438. The gap between Darija and Masri in tokens (482.3M against 28.0M) is therefore one of document length, not of duplicate removal.

\paragraph{The seed language as a label.} Only 10,618 \africcseed documents are on a seed host for which a contributor recorded a language, and only 1,340 take their language from that record (\S\ref{sec:lid}). Pages for which the seed record is the only evidence are mostly not in the recorded language: 6,848 such pages carry a pivot label from GlotLID, 6,833 of them English, most of them on four hosts, with approximately 2,260 on capitalethiopia.com, recorded as \lang{amh}; 1,890 on apics-online.info, recorded as \lang{pcm}; 520 on citizen.digital, recorded as \lang{luo}; and 270 on presidency.gov.za, recorded as \lang{xho}. The third acceptance signal of \S\ref{sec:lid} therefore excludes pages whose top GlotLID label is a pivot, and these pages are in the pivot track.

\paragraph{Empty \fw{} configurations.} Of those 507 configurations, 187 contribute nothing. None is empty at source: each holds \fw documents, at most about 230 of them, but none of those passes GlotLID re-confirmation, the 300-character minimum and deduplication together. The empty configurations are therefore a result of our filtering. Configurations are also not languages, since a language written in two scripts has two of them.

\paragraph{\fw{} retention, in full.} Of 10,525,235 documents processed we retained 10,146,834 (96.4\%): 9,668,975 confirmed by GlotLID and 477,859 kept on the \fw label where the GlotLID re-check could not be applied. We dropped 69,419 for having no text, 2,726 as boilerplate, 240,778 as duplicates and 3,653 as non-African, because GlotLID assigned them a non-African language outside the pivot allowlist, and routed 61,825 to the pivot allowlist. The 477,859 are documents whose \fw language is not in the label set of the fixed GlotLID version, so the re-check cannot be run on them. The AfroLID cross-check agreed on 74 of 88 sampled documents (84\%).

\paragraph{From \africcseed to the combined corpus.} Of the 65,730 \africcseed documents, 145 are exact duplicates of other \africcseed documents. A further 23,927 are removed by the deduplication of \S\ref{sec:cleaning}, almost all of them by its near-duplicate filter, which compares the documents of one language across all sources, so they are near-copies either of each other or of pages the other sources hold. That leaves 41,658 distinct documents in the combined corpus, every one of them in the 65,730. Counted with the five documents that share their first 600 characters with another, they are 41,663, all of which pass the 300-character floor and are tokenised. Of the 41,658, 358 share a 600-character prefix with a document of at least one other source. Counted per source, and so counting a document once for each source it matches, the shares are HPLT-v2 147, \fw 105, WURA 81, GlotCC-v1 45 and MADLAD-400 none. Matching only within the same language, 41,356 (99.28\%) are unmatched. By language the unmatched share is lowest for \lang{twi} (6 of 7 documents), \lang{tsn} (92.0\%) and \lang{plt} (96.8\%), and is 100\% for \lang{hau}, \lang{pcm}, \lang{sna}, \lang{xho}, \lang{lug}, \lang{kab}, \lang{nde}, \lang{nya} and \lang{tzm}.

\paragraph{Overlap between sources.} \Cref{tab:overlap} counts, for each pair of the six web-crawl sources, the documents whose first 600 characters hash identically, in the combined corpus before tokenisation, that is, after the exact and near-duplicate removal of \S\ref{sec:cleaning}. The counts are of shared hashes, so a page repeated within one source counts once. Because the full texts were already deduplicated, a shared prefix here marks two documents that begin alike but differ further on. The curation run did not log which source each removed duplicate matched, so we cannot report the overlap before deduplication.

\begin{table}[htbp]
\centering\small\setlength{\tabcolsep}{2.4pt}
\begin{tabular}{lrrrrrr}
\toprule
 & FW2 & HPLT & WURA & MAD & GCC & Seed \\
\midrule
FW2 & \cellcolor{black!8}\textit{6.51M} & \cellcolor{ovl!52}4.50\% & \cellcolor{ovl!31}0.31\% & \cellcolor{ovl!21}0.08\% & \cellcolor{ovl!55}6.94\% & \cellcolor{ovl!29}0.25\% \\
HPLT & \cellcolor{ovl!52}142,295 & \cellcolor{black!8}\textit{3.16M} & \cellcolor{ovl!26}0.17\% & \cellcolor{ovl!7}0.01\% & \cellcolor{ovl!42}1.21\% & \cellcolor{ovl!31}0.35\% \\
WURA & \cellcolor{ovl!31}15,949 & \cellcolor{ovl!26}5,247 & \cellcolor{black!8}\textit{5.21M} & \cellcolor{ovl!23}0.11\% & \cellcolor{ovl!33}0.41\% & \cellcolor{ovl!27}0.19\% \\
MAD & \cellcolor{ovl!21}1,990 & \cellcolor{ovl!7}333 & \cellcolor{ovl!23}2,685 & \cellcolor{black!8}\textit{2.44M} & \cellcolor{ovl!20}0.07\% & 0 \\
GCC & \cellcolor{ovl!55}20,076 & \cellcolor{ovl!42}3,495 & \cellcolor{ovl!33}1,197 & \cellcolor{ovl!20}204 & \cellcolor{black!8}\textit{289.1K} & \cellcolor{ovl!22}0.11\% \\
Seed & \cellcolor{ovl!29}105 & \cellcolor{ovl!31}147 & \cellcolor{ovl!27}81 & 0 & \cellcolor{ovl!22}45 & \cellcolor{black!8}\textit{41.7K} \\
\bottomrule
\end{tabular}
\caption{Documents shared between the six web-crawl sources, by an MD5 hash of the first 600 characters of the cleaned text, after deduplication. FW2=\fw, HPLT=HPLT-v2, MAD=MADLAD-400, GCC=GlotCC-v1, Seed=\africcseed. The diagonal (italic) gives each source's distinct hashes. Below the diagonal is the number of hashes two sources share; above it, the same count as a percentage of the smaller source's distinct hashes. Shading follows that percentage on a log scale, darker for more overlap.}
\label{tab:overlap}
\end{table}

\begin{table}[htbp]
\centering
\resizebox{\columnwidth}{!}{
\begin{tabular}{lrr}
\toprule
Language & Documents & Tokens \\
\midrule
English & 222,162 & 145,137,593 \\
Arabic (MSA) & 68,650 & 46,892,379 \\
French & 49,438 & 30,983,417 \\
Portuguese & 16,942 & 13,220,426 \\
Seed-record pages, mostly English & 6,312 & 2,870,369 \\
\midrule
\textbf{Total} & \textbf{363,504} & \textbf{239,104,184} \\
\bottomrule
\end{tabular}
}
\caption{African-published pivot-language text, held apart from the corpus totals. The last row is the pages that only the seed record would have accepted as African (Appendix~\ref{app:detail}), after deduplication against the rest of the track.}
\label{tab:pivot}
\end{table}

\begin{table}[htbp]
\centering
\resizebox{\columnwidth}{!}{
\begin{tabular}{lr}
\toprule
Label & Documents \\
\midrule
politics                      &    124,638 \\
sports                        &     48,693 \\
health                        &     42,341 \\
business                      &     40,366 \\
entertainment                 &     23,913 \\
religion                      &     21,802 \\
technology                    &     12,426 \\
\textit{seven named subtotal} & \textit{314,179} \\
\midrule
\texttt{other} (non-news)     &  3,690,041 \\
below 0.5 confidence          &      7,286 \\
\midrule
\textbf{scored}               & \textbf{4,011,506} \\
not scored (language not covered) &  6,203,912 \\
\midrule
\textbf{profiled subset}      & \textbf{10,215,418} \\
\bottomrule
\end{tabular}
}
\caption{Topic labels over the profiled subset. The classifier predicts eight labels, the seven MasakhaNEWS topics and \texttt{other}, and runs only on the 16 languages it covers, which is why most of the subset is unscored.}
\label{tab:topics}
\end{table}

\paragraph{Topic-classifier training.} We train on 25,255 examples with 3,552 for validation and 6,683 held out for test, plus the 4,402 out-of-topic negatives that form the \texttt{other} class. AfroXLMR-base trains stably at learning rate 1e-5 over five epochs and reaches macro-F1 0.892; AfroXLMR-large collapsed to the majority class at 2e-5 in bf16, reaching only the 25.6\% ``politics'' base rate.

\paragraph{Why the Gemma-4 tokeniser.} \Cref{tab:fertility} gives our fertility measurements. Over 40 African languages Gemma-4 averages 2.36 tokens per word, the lowest of the four, and it stays near three tokens per word on Ge'ez script, where the gpt-oss tokeniser exceeds eight. On the 38 Latin- and Arabic-script languages alone gpt-oss is lower (2.15 against 2.33), so the choice is driven by the Ge'ez languages. Text for \lang{hau}, \lang{zul} and \lang{tso} is the corrected FLORES of the \texttt{flores-fix-4-africa} release, and for the other languages text sampled from a separate instruction dataset of our own, so the averages are indicative only, not benchmark figures.

\begin{table}[htbp]
\centering\small\setlength{\tabcolsep}{4pt}
\resizebox{\columnwidth}{!}{
\begin{tabular}{lrrrr}
\toprule
Tokeniser & Vocab & 40 langs & \lang{amh} & \lang{tir} \\
\midrule
Gemma-4 (E2B) & 262K & 2.36 & 2.69 & 3.14 \\
Llama-4 Maverick & 200K & 2.42 & 3.36 & 3.91 \\
gpt-oss-20b & 200K & 2.45 & 8.38 & 8.19 \\
Qwen3-8B & 152K & 2.71 & 6.11$^\dagger$ & 5.95$^\dagger$ \\
\bottomrule
\end{tabular}
}
\caption{Tokeniser fertility, tokens per word, averaged over 40 African languages and for the two Ge'ez-script languages. $^\dagger$Measured separately, on 400 documents per language; on the same documents Gemma-4 gives 3.06 for \lang{amh} and 3.63 for \lang{tir}.}
\label{tab:fertility}
\end{table} One reference tokeniser also keeps the per-source and per-language counts comparable, while a different tokeniser would shift the totals unevenly from language to language.

\section{The calls for participation}
\label{app:calls}

We circulated two public calls through the Masakhane channels and on LinkedIn in 2025. We reproduce them here with light reformatting, because their wording defines what we asked contributors for.
\paragraph{Call 1}
\begin{quote}\small
Africa is rich in languages, but where is the data? Example: Nigeria: 223M people, 520 languages. South Africa: 61M people, 20 languages. Ethiopia: 123M people, 87 languages. Cameroon: 29M people, 273 languages (source: Ethnologue, \citealp{ethnologue2024}). We're building open datasets for African languages, but many are still missing. Let's change that! Together, we can make African languages visible in the digital world. Please contribute links, texts, or resources for as many languages and countries as you can. See more details in the project call, including country-specific data collection workbooks.
\end{quote}

\paragraph{Call 2}
\begin{quote}\small
Let us build language technology for African languages! Are you tired of looking for quality data for African languages, or complaining about it? Do you want to see African languages represented in the digital space like high-resource languages? Do you believe African languages are being left behind in the current wave of AI development? Are you looking for meaningful ways to contribute to and support the growth of language technologies for African communities? If yes, this call is for you. In collaboration with Common Crawl, we are on a mission to put African languages on the digital map, and we can't do it without you. Join us as we build open, high-quality datasets that power machine translation, language modeling, speech technologies, and more. Together, we can decolonize access to knowledge and ensure African languages thrive in the age of AI. Please read the project call for participation to learn how to participate.
\end{quote}

\paragraph{What a workbook records.} For each URL: the country, the language entered as free text and normalised later, the contributor, and an optional note, for example ``dataset, needs downloading'' for pages that host downloadable corpora instead of running text.

\section{Per-country contributions}
\label{app:contributions}

\paragraph{From the workbooks to the seeds.} The list we shared was an earlier export of the workbooks: 748 rows, 15 of which sit on a copy of the Hausa worksheet, so 733 entries; \Cref{tab:contributions} counts 737 because three Kikuyu URLs and one Gungbe URL were added afterwards. Not every row could serve as a seed. Of the 748 rows, twenty-two are page titles or bare site names with no link, seven are links to downloadable datasets and six sit on placeholder worksheets, which leaves 713 rows and, since two of them hold two links each, 715 URLs. Of these, 29 repeat a URL already in the list, among them 15 of the 16 links on the Hausa copy, so 686 distinct URLs served as seeds.
\begin{table}[ht!]
\centering\setlength{\tabcolsep}{4pt}
\resizebox{\columnwidth}{!}{
\begin{tabular}{p{2cm}rrp{3.6cm}}
\toprule
Country & URLs & Contrib. & Languages (URLs) \\
\midrule
Nigeria & 210 & 25 & Hausa (114), Igbo (32), Yoruba (29), Nigerian Pidgin (21), English (14) \\
Kenya & 73 & 7 & Swahili (51), Luo (16), Kikuyu (6) \\
Ethiopia & 69 & 13 & Amharic (37), Afaan Oromo (15), Tigrinya (15), Somali (1), Wolaytta (1) \\
Zimbabwe & 69 & 3 & Shona (68), isiZulu (1) \\
Egypt & 64 & 3 & Arabic (Standard) (52), Arabic (Egyptian) (5) \\
Uganda & 60 & 5 & Luganda (30), English (14), Rutooro-Runyoro (13), Runyankole-Rukiga (2), Acholi (1) \\
Niger & 50 & 1 & Hausa (50) \\
South Africa & 41 & 3 & isiZulu (21), isiXhosa (14), Northern Sotho (4), Swazi (2) \\
Somalia & 34 & 3 & Somali (34) \\
Benin & 20 & 1 & Fon (11), Gungbe (9) \\
Tanzania & 15 & 1 & Swahili (15) \\
Lesotho & 12 & 2 & Sesotho (12) \\
DRC & 7 & 1 & Lingala (5), Tshiluba (2) \\
Cameroon & 6 & 1 & Hausa (3) \\
Tunisia & 4 & 2 & Tunisian Arabic (4) \\
Cote d'Ivoire & 1 & 1 & Dioula (1) \\
Morocco & 1 & 1 & Darija (1) \\
Rwanda & 1 & 1 & Kinyarwanda (1) \\
\midrule
\textbf{Total} & \textbf{737} & \textbf{67} & 32 named African varieties \\
\bottomrule
\end{tabular}
}
\caption{Seed URLs in the AfriCC country workbooks as of September 2026, by country. Contributor counts are of people who entered at least one URL, counted once per country, which gives 67 unique people across countries. A further 11 people entered a name without a URL. The list handed to Common Crawl in 2025 contained 733 of these URLs; three Kikuyu URLs and one Gungbe URL were added afterwards. Language labels are as entered by contributors. A duplicate sheet and a few placeholder labels (7 dataset pointers, 3 unlabelled) are omitted from the language column.}
\label{tab:contributions}
\end{table}

\section{The seeding protocol}
\label{app:protocol}

We state the procedure as a protocol so that we or another community can repeat it for the languages still missing. It has seven steps. Steps 1 to 4 and 7 belong to the community; steps 5 and 6 belong to the crawler operator.

\begin{enumerate}\itemsep0pt
  \item \textbf{Call.} Circulate an open call through the community's own channels. It asks for web pages in the language, names the kinds of page wanted (news, blogs, religious and government sites, forums), and states the incentive, which in our case was representation of the language and an offer of co-authorship, with no minimum number of URLs. Publish the text of the call with the corpus (Appendix~\ref{app:calls}).
  \item \textbf{Workbooks.} Contributors enter URLs in one workbook per country, one sheet per language and one row per contribution, recording the URL, the contributor's name and an optional note. The workbook is the unit of the per-country accounting in Appendix~\ref{app:contributions}.
  \item \textbf{Validation and normalisation.} Build the seed list from the workbooks with a script. Contributors often put several URLs in one cell separated by commas, so split them and keep each only if it is a syntactically valid \texttt{http(s)} URL. Keep a URL once even where it appears in several sheets, and skip template and placeholder sheets. The sheet name gives the language; map it to an ISO 639-3 code with a fixed table of label-to-code overrides and the same code mapping the rest of the pipeline uses, correcting by hand any label the script cannot map. The result is one row per URL with the link, the code, the country, the contributor and the source sheet.
  \item \textbf{Hand-off.} Hand the URLs to the crawler operator and record the date. URLs entered after that date stay in the released list but are marked as not part of the crawl. In the first round this was four URLs.
  \item \textbf{Crawl and expansion.} The operator adds the URLs to its seed list for a fixed period, three months in the first round. It then expands the seed hosts to the hosts they link to through its host-level web graph and intersects the resulting hosts with the URL index of the crawl that follows the seeding period.
  \item \textbf{Return.} The operator returns a discovery index in the format of Common Crawl's URL index, one row per matching page with the URL, host, WARC location, HTTP status, MIME type and the crawl's own language tag. Everything downstream works from this file, and the language recorded for each seed host is carried into it as one of the acceptance signals of \S\ref{sec:lid}.
  \item \textbf{Release.} Release the seed list with the corpus, including the URLs added after the hand-off with their status, together with the per-country and per-language counts.
\end{enumerate}

In the first round, step 3 was the least formal. Common Crawl needs only the URLs, so we normalised the language labels after the hand-off, when we first needed the seed language as an acceptance signal. We recommend running the whole of step 3 before the hand-off, so that the operator receives a deduplicated list and the labels are checked while the contributors are still reachable. We also recommend checking, as soon as the index is returned, which seed hosts it contains: in the first round only 87 of the 466 distinct seed hosts had a row, and no site seeded for Acholi, Dioula, Kikuyu, Tshiluba or Wolaytta was among them (Appendix~\ref{app:detail}).

\section{Languages in the discovery index}
\label{app:index-langs}

\Cref{tab:discard} gives the primary content-language of all 28,754,921 rows of the discovery index, as tagged by Common Crawl's own CLD2 detector, for the sixteen largest languages. Most of the index is high-resource text, and English alone is more than half of it, which is why the metadata filter of \S\ref{sec:africc} drops most rows before any fetch.

\begin{table}[htbp]
\centering\setlength{\tabcolsep}{5pt}
\begin{tabular}{lrlr}
\toprule
Lang & Pages & Lang & Pages \\
\midrule
\lang{eng} & 15,001,050 & \lang{deu} & 444,367 \\
\lang{rus} & 2,272,566 & \lang{jpn} & 434,872 \\
\lang{spa} & 1,502,580 & \lang{fas} & 392,004 \\
(none) & 1,031,964 & \lang{pol} & 304,881 \\
\lang{ara} & 1,027,336 & \lang{ita} & 194,922 \\
\lang{fra} & 782,664 & \lang{tur} & 169,452 \\
\lang{por} & 731,160 & \lang{nld} & 152,861 \\
\lang{zho} & 722,963 & \lang{vie} & 152,329 \\
\bottomrule
\end{tabular}
\caption{Primary CLD2 content-language of the 28,754,921-page discovery index (sixteen largest). The ten largest are all non-African; the metadata filter drops the 27,496,984 pages ($\approx$95.6\%) that carry no African-language signal before any fetch.}
\label{tab:discard}
\end{table}

\section{Lessons carried over from CommonLID}
\label{app:lessons}

CommonLID \citep{suarez-etal-2026-commonlid} was built over the same period, on Common Crawl text sampled with the same LID models we use. Five of its findings changed decisions here.

\begin{enumerate}\itemsep0pt
  \item \textbf{LID on web text is harder than LID on benchmarks.} No model reached 75\% F1 across all the CommonLID evaluation sets, and the high-coverage models fall sharply when they move from clean benchmark text to web text: over the languages each one covers, GlotLID drops from 96.5 on FLORES+ to 68.6 on CommonLID and OpenLID-v2, the second release of OpenLID \citep{burchell-etal-2023-open}, from 90.4 to 68.0. So for our own extraction we do not rely on one model: we run two with different architectures and training data, save both predictions, and tag each accepted document by how many independent signals support it (\S\ref{sec:lid}).
  \item \textbf{Coverage and precision pull against each other.} Over the 294 language varieties that GlotLID, FUN-LangID and AfroLID all cover, GlotLID scored 88.7 F1 at a 0.02\% false-positive rate against AfroLID's 71.8 at 0.7\%, a rate some thirty times higher, while AfroLID covers far fewer languages. Running both shows where they disagree, and a document both support is marked more certain than one only one supports. Where AfroLID abstains by design, as on the Arabic dialects, we use GlotLID alone and say so.
  \item \textbf{Boilerplate gets a language label before it gets filtered.} Every one of the 16 lines that drew four or more different labels from CommonLID's annotators was boilerplate: ``Post a Comment'' was tagged \lang{ind}, \lang{mal}, \lang{vie}, \lang{swh} and \lang{eng}. A third of the lines that drew three labels were English boilerplate such as ``Related Articles''. We therefore run the boilerplate and alphabetic-ratio filters before LID and not after, so such text never reaches the classifier (\S\ref{sec:cleaning}).
  \item \textbf{Macro- and micro-language labels are not errors.} Of the 2,043 lines where two annotators gave different labels, over half were \lang{arb}/\lang{ara} (746 lines) or \lang{arb}/\lang{arz} (283). Our relaxed agreement metric therefore counts a macrolanguage and its member as agreeing, while the strict metric, our main measure, does not (\S\ref{sec:lid-agreement}).
  \item \textbf{For languages no model covers, human review is the only check.} CommonLID selected its samples with existing LID models, so, as its authors put it, only data already recognised by a LID system could be selected, and texts in unsupported languages were extremely difficult to collect at all. We record the languages where the two models disagree systematically, or where one has no coverage, and flag them instead of accepting or dropping them without comment. Annotation is ongoing; its design is in \S\ref{sec:review} and Appendix~\ref{app:review}.
\end{enumerate}

\section{Language coverage across all six sources}
\label{app:coverage}

\Cref{tab:coverage-top30} gives the 30 largest languages by text size, with which of the six sources carry each. Source reach over the whole corpus is GlotCC-v1 234 languages, MADLAD-400 77, HPLT-v2 48, \fw 46, \africcseed 26 and WURA 19, for a union of 254. Of those, 51 are main-track languages and 203 are the coverage tail. The 254 is a count of ISO 639-3 codes, so a macrolanguage and its individual variety are counted separately wherever both reach us. The complete table of 254 languages will be released as a CSV in the repository.

\begin{table*}[t]
\centering\small
\begin{tabular}{llrlr}
\toprule
\textbf{lang} & \textbf{track} & \textbf{\#src} & \textbf{sources} & \textbf{text size} \\
\midrule
afr & main & 6 & af fw gc hp md wu & 21.1 GB \\
swh$^{*}$ & main & 6 & af fw gc hp md wu & 12.4 GB \\
amh & main & 6 & af fw gc hp md wu & 5.5 GB \\
som & main & 6 & af fw gc hp md wu & 5.0 GB \\
hau & main & 6 & af fw gc hp md wu & 3.0 GB \\
plt$^{*}$ & main & 6 & af fw gc hp md wu & 2.7 GB \\
ary & main & 1 & fw & 2.5 GB \\
kin & main & 6 & af fw gc hp md wu & 1.8 GB \\
xho & main & 6 & af fw gc hp md wu & 1.2 GB \\
zul & main & 6 & af fw gc hp md wu & 1.1 GB \\
ibo & main & 6 & af fw gc hp md wu & 990 MB \\
nya & main & 6 & af fw gc hp md wu & 897 MB \\
yor & main & 6 & af fw gc hp md wu & 870 MB \\
sna & main & 6 & af fw gc hp md wu & 825 MB \\
sot & main & 6 & af fw gc hp md wu & 769 MB \\
tir & main & 6 & af fw gc hp md wu & 593 MB \\
arz & main & 1 & wu & 476 MB \\
run & main & 5 & af fw gc hp md & 335 MB \\
gaz & main & 5 & af fw gc hp md & 269 MB \\
lin & main & 5 & af fw gc hp md & 157 MB \\
lug & main & 5 & af fw gc hp md & 157 MB \\
tsn & main & 5 & af fw gc hp md & 86 MB \\
tso & tail & 3 & gc hp md & 85 MB \\
pcm & main & 3 & af fw gc & 66 MB \\
kab & main & 4 & af fw gc hp & 67 MB \\
ewe & main & 3 & fw gc hp & 60 MB \\
nso & tail & 3 & gc hp md & 57 MB \\
nde & main & 3 & af fw gc & 49 MB \\
\bottomrule
\end{tabular}
\caption{Coverage across the six web-crawl sources, for the 30 largest of the 254 languages. \textit{track} is the tokenisation track of \S\ref{sec:coverage}; \textit{\#src} is how many of the six sources carry the language, with af=\africcseed, fw=\fw, gc=GlotCC-v1, hp=HPLT-v2, md=MADLAD-400, wu=WURA. Sizes are bytes of cleaned text in the combined corpus, after deduplication but before the 300-character floor and tokenisation, and include any Wikipedia or AfroLM text for the language. All 254 languages together come to 63.9~GB on this measure. $^{*}$WURA labels these two with the macrolanguage code while the other five sources use the individual code, so each is one language under two codes: Swahili as \lang{swh} 9.0~GB plus \lang{swa} 3.5~GB, and Malagasy as \lang{plt} 2.2~GB plus \lang{mlg} 531~MB. We report each as a single row here, which is why 30 codes give 28 rows; the release keeps both codes. Darija (\lang{ary}) reaches us through \fw alone and Masri (\lang{arz}) through WURA alone. The remaining 224 languages, all under 50~MB, will be in the released CSV.}
\label{tab:coverage-top30}
\end{table*}

\begin{figure}[htbp]
\centering
\includegraphics{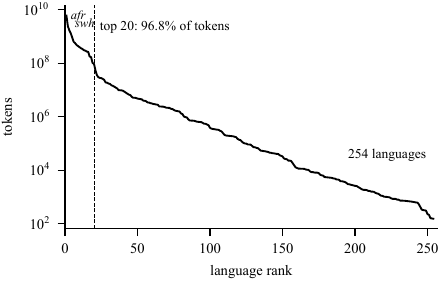}
\caption{Tokens per language against rank, over all 254 languages. The scale is logarithmic. The span is six orders of magnitude, from 6.04B tokens for Afrikaans to 154 for Makonde; the twenty largest hold 96.8\%. Counts are the full tokenised content per language, 17.90B in all, which includes the 0.27B tokens of Wikipedia and AfroLM text that \S\ref{sec:intro} leaves out of the corpus totals. Without that text, Afrikaans has 5.97B tokens.}
\label{fig:longtail}
\end{figure}

\section{Per-language document counts for the team-built sources}
\label{app:percounts}

\Cref{tab:per-language-full} gives per-language confirmed-document counts for the two sources we built ourselves, \africcseed and the \fw subset, over the 316 language labels those two confirm between them. This is the LID-confirmed count of \S\ref{sec:coverage} and not the count of languages in the combined corpus, so it is larger than the 254 of Appendix~\ref{app:coverage}: it counts every language either source confirmed, before the African-registry check and cross-source deduplication. The four integrated corpora are not broken out here because \emph{confirmed} is a property of our own two-model run, which touched only these two sources. For the other four the GlotLID re-check is the acceptance test itself, so a per-language confirmed count would always equal the retained count; the same problem limits the agreement tables of Appendix~\ref{app:lid}. Their per-language sizes in the combined corpus are in \Cref{tab:coverage-top30} and their per-source totals in \Cref{tab:persource}.

\begin{table*}[p]
\centering\setlength{\tabcolsep}{5pt}
\resizebox{\textwidth}{!}{%
\begin{tabular}{lrrr|lrrr|lrrr|lrrr}
\toprule
lang & Seed & FW-2 & total & lang & Seed & FW-2 & total & lang & Seed & FW-2 & total & lang & Seed & FW-2 & total \\
\midrule
\texttt{ary} & 349 & 2,272,234 & 2,272,583 & \texttt{loz} & 22 & 3,691 & 3,713 & \texttt{her} & 24 & 1,259 & 1,283 & \texttt{men} & 0 & 539 & 539 \\
\texttt{afr} & 1,502 & 1,862,557 & 1,864,059 & \texttt{crs} & 0 & 3,702 & 3,702 & \texttt{nyu} & 0 & 1,249 & 1,249 & \texttt{mdy} & 0 & 527 & 527 \\
\texttt{swh} & 17,261 & 1,191,035 & 1,208,296 & \texttt{twi} & 7 & 3,179 & 3,186 & \texttt{alz} & 0 & 1,238 & 1,238 & \texttt{kyq} & 0 & 521 & 521 \\
\texttt{som} & 13,087 & 1,051,275 & 1,064,362 & \texttt{pcm} & 613 & 2,300 & 2,913 & \texttt{mer} & 0 & 1,222 & 1,222 & \texttt{tum} & 1 & 514 & 515 \\
\texttt{arz} & 925 & 829,931 & 830,856 & \texttt{lub} & 0 & 2,872 & 2,872 & \texttt{kwy} & 0 & 1,123 & 1,123 & \texttt{gof} & 0 & 511 & 511 \\
\texttt{hau} & 1,885 & 558,873 & 560,758 & \texttt{tog} & 1 & 2,817 & 2,818 & \texttt{naq} & 32 & 1,085 & 1,117 & \texttt{kqn} & 0 & 505 & 505 \\
\texttt{amh} & 1,154 & 405,464 & 406,618 & \texttt{tzm} & 7 & 2,661 & 2,668 & \texttt{ada} & 0 & 1,003 & 1,003 & \texttt{xon} & 0 & 503 & 503 \\
\texttt{kin} & 3,392 & 319,052 & 322,444 & \texttt{luo} & 0 & 2,631 & 2,631 & \texttt{fuv} & 0 & 968 & 968 & \texttt{adj} & 0 & 498 & 498 \\
\texttt{plt} & 8,340 & 266,419 & 274,759 & \texttt{wal} & 0 & 2,588 & 2,588 & \texttt{vmw} & 0 & 952 & 952 & \texttt{yal} & 0 & 495 & 495 \\
\texttt{xho} & 165 & 251,742 & 251,907 & \texttt{nbl} & 76 & 2,496 & 2,572 & \texttt{mgr} & 0 & 949 & 949 & \texttt{spy} & 0 & 491 & 491 \\
\texttt{zul} & 401 & 125,530 & 125,931 & \texttt{dag} & 564 & 1,997 & 2,561 & \texttt{gur} & 0 & 941 & 941 & \texttt{gux} & 0 & 469 & 469 \\
\texttt{nya} & 53 & 99,611 & 99,664 & \texttt{nzi} & 0 & 2,470 & 2,470 & \texttt{taq} & 0 & 933 & 933 & \texttt{kez} & 0 & 467 & 467 \\
\texttt{ibo} & 217 & 96,406 & 96,623 & \texttt{lua} & 0 & 2,283 & 2,283 & \texttt{seh} & 0 & 928 & 928 & \texttt{dyi} & 0 & 461 & 461 \\
\texttt{sot} & 1,015 & 89,866 & 90,881 & \texttt{bam} & 0 & 2,211 & 2,211 & \texttt{zne} & 0 & 876 & 876 & \texttt{lgg} & 0 & 456 & 456 \\
\texttt{sna} & 472 & 83,283 & 83,755 & \texttt{kng} & 0 & 2,171 & 2,171 & \texttt{bum} & 0 & 858 & 858 & \texttt{dyo} & 0 & 450 & 450 \\
\texttt{yor} & 357 & 76,908 & 77,265 & \texttt{iso} & 0 & 2,131 & 2,131 & \texttt{koo} & 0 & 833 & 833 & \texttt{thk} & 0 & 446 & 446 \\
\texttt{run} & 1,956 & 72,403 & 74,359 & \texttt{mos} & 0 & 2,117 & 2,117 & \texttt{skg} & 0 & 803 & 803 & \texttt{suk} & 0 & 441 & 441 \\
\texttt{tir} & 6,346 & 67,558 & 73,904 & \texttt{tiv} & 0 & 2,071 & 2,071 & \texttt{shi} & 0 & 785 & 785 & \texttt{mif} & 0 & 439 & 439 \\
\texttt{gaz} & 716 & 47,033 & 47,749 & \texttt{ssw} & 96 & 1,930 & 2,026 & \texttt{teo} & 0 & 784 & 784 & \texttt{cce} & 0 & 428 & 428 \\
\texttt{aeb} & 2 & 38,378 & 38,380 & \texttt{bba} & 0 & 2,015 & 2,015 & \texttt{bin} & 0 & 781 & 781 & \texttt{bjv} & 0 & 424 & 424 \\
\texttt{lug} & 315 & 34,057 & 34,372 & \texttt{sgc} & 0 & 1,924 & 1,924 & \texttt{tsc} & 7 & 772 & 779 & \texttt{enb} & 0 & 423 & 423 \\
\texttt{nde} & 6 & 22,549 & 22,555 & \texttt{ach} & 0 & 1,781 & 1,781 & \texttt{sop} & 0 & 770 & 770 & \texttt{kkj} & 0 & 421 & 421 \\
\texttt{lin} & 1,609 & 20,857 & 22,466 & \texttt{bem} & 0 & 1,781 & 1,781 & \texttt{ndc} & 0 & 763 & 763 & \texttt{irk} & 0 & 420 & 420 \\
\texttt{kab} & 31 & 11,184 & 11,215 & \texttt{guw} & 0 & 1,697 & 1,697 & \texttt{urh} & 0 & 748 & 748 & \texttt{lam} & 0 & 420 & 420 \\
\texttt{ndo} & 49 & 8,825 & 8,874 & \texttt{nyn} & 6 & 1,676 & 1,682 & \texttt{dik} & 0 & 738 & 738 & \texttt{bss} & 0 & 414 & 414 \\
\texttt{mfe} & 0 & 8,560 & 8,560 & \texttt{dyu} & 0 & 1,648 & 1,648 & \texttt{rnd} & 0 & 712 & 712 & \texttt{heh} & 0 & 407 & 407 \\
\texttt{nso} & 2,106 & 5,991 & 8,097 & \texttt{toi} & 0 & 1,647 & 1,647 & \texttt{mas} & 0 & 710 & 710 & \texttt{nba} & 0 & 403 & 403 \\
\texttt{kik} & 0 & 7,282 & 7,282 & \texttt{fon} & 0 & 1,560 & 1,560 & \texttt{yom} & 0 & 698 & 698 & \texttt{gog} & 0 & 402 & 402 \\
\texttt{ewe} & 0 & 6,872 & 6,872 & \texttt{cop} & 0 & 1,555 & 1,555 & \texttt{dop} & 0 & 695 & 695 & \texttt{mfi} & 0 & 402 & 402 \\
\texttt{tso} & 90 & 6,753 & 6,843 & \texttt{fuf} & 0 & 1,526 & 1,526 & \texttt{jbu} & 0 & 668 & 668 & \texttt{cwt} & 0 & 394 & 394 \\
\texttt{wol} & 133 & 6,346 & 6,479 & \texttt{acd} & 0 & 1,513 & 1,513 & \texttt{xsm} & 0 & 662 & 662 & \texttt{nfr} & 0 & 392 & 392 \\
\texttt{tsn} & 87 & 5,934 & 6,021 & \texttt{bci} & 0 & 1,478 & 1,478 & \texttt{mfq} & 0 & 659 & 659 & \texttt{mzw} & 0 & 391 & 391 \\
\texttt{swc} & 27 & 5,818 & 5,845 & \texttt{sid} & 0 & 1,463 & 1,463 & \texttt{dua} & 0 & 626 & 626 & \texttt{dts} & 0 & 390 & 390 \\
\texttt{kea} & 9 & 5,434 & 5,443 & \texttt{kam} & 0 & 1,434 & 1,434 & \texttt{dig} & 0 & 621 & 621 & \texttt{mcu} & 0 & 389 & 389 \\
\texttt{rcf} & 0 & 5,030 & 5,030 & \texttt{tbz} & 0 & 1,407 & 1,407 & \texttt{nhu} & 0 & 620 & 620 & \texttt{guz} & 0 & 388 & 388 \\
\texttt{efi} & 0 & 4,535 & 4,535 & \texttt{kwn} & 21 & 1,327 & 1,348 & \texttt{sus} & 0 & 614 & 614 & \texttt{hay} & 0 & 387 & 387 \\
\texttt{sag} & 0 & 4,275 & 4,275 & \texttt{umb} & 0 & 1,307 & 1,307 & \texttt{gmv} & 0 & 590 & 590 & \texttt{gde} & 0 & 383 & 383 \\
\texttt{kua} & 80 & 4,002 & 4,082 & \texttt{bqc} & 0 & 1,302 & 1,302 & \texttt{ffm} & 0 & 575 & 575 & \texttt{kao} & 0 & 380 & 380 \\
\texttt{gaa} & 0 & 3,837 & 3,837 & \texttt{kbp} & 0 & 1,294 & 1,294 & \texttt{nqo} & 0 & 572 & 572 & \texttt{kbr} & 0 & 380 & 380 \\
\texttt{ven} & 79 & 3,639 & 3,718 & \texttt{kmb} & 0 & 1,291 & 1,291 & \texttt{gkn} & 0 & 559 & 559 & \texttt{kqp} & 0 & 379 & 379 \\
\bottomrule
\end{tabular}}
\caption{Confirmed African documents per language (ISO 639-3), all 316 languages, sorted by total and read column-group by column-group. The table runs over this page and the next. Seed is the community-seeded extraction of \S\ref{sec:africc} and FW-2 is the revalidated FineWeb-2 subset. The totals are 65,730 for \africcseed, 10,146,834 for FineWeb-2 and 10,212,564 combined.}
\label{tab:per-language-full}
\end{table*}
\begin{table*}[p]
\centering\setlength{\tabcolsep}{5pt}
\resizebox{\textwidth}{!}{%
\begin{tabular}{lrrr|lrrr|lrrr|lrrr}
\toprule
lang & Seed & FW-2 & total & lang & Seed & FW-2 & total & lang & Seed & FW-2 & total & lang & Seed & FW-2 & total \\
\midrule
\texttt{ntr} & 0 & 378 & 378 & \texttt{meq} & 0 & 296 & 296 & \texttt{tll} & 0 & 171 & 171 & \texttt{box} & 0 & 50 & 50 \\
\texttt{avu} & 0 & 371 & 371 & \texttt{kss} & 0 & 292 & 292 & \texttt{kcg} & 0 & 170 & 170 & \texttt{fue} & 0 & 50 & 50 \\
\texttt{bdh} & 0 & 369 & 369 & \texttt{fuh} & 0 & 291 & 291 & \texttt{bqp} & 0 & 168 & 168 & \texttt{xuo} & 0 & 50 & 50 \\
\texttt{spp} & 0 & 369 & 369 & \texttt{bfd} & 0 & 289 & 289 & \texttt{kyf} & 0 & 164 & 164 & \texttt{lai} & 0 & 44 & 44 \\
\texttt{chw} & 0 & 365 & 365 & \texttt{lia} & 0 & 285 & 285 & \texttt{eko} & 0 & 161 & 161 & \texttt{hav} & 6 & 37 & 43 \\
\texttt{ngl} & 0 & 364 & 364 & \texttt{gvl} & 0 & 284 & 284 & \texttt{bsq} & 0 & 153 & 153 & \texttt{ses} & 0 & 43 & 43 \\
\texttt{lee} & 0 & 363 & 363 & \texttt{nnb} & 0 & 283 & 283 & \texttt{xmv} & 0 & 153 & 153 & \texttt{lip} & 0 & 42 & 42 \\
\texttt{kki} & 0 & 362 & 362 & \texttt{kde} & 0 & 282 & 282 & \texttt{amf} & 0 & 152 & 152 & \texttt{cme} & 0 & 41 & 41 \\
\texttt{lue} & 0 & 360 & 360 & \texttt{mfz} & 0 & 282 & 282 & \texttt{nin} & 0 & 150 & 150 & \texttt{gqr} & 0 & 39 & 39 \\
\texttt{ozm} & 0 & 359 & 359 & \texttt{muh} & 0 & 282 & 282 & \texttt{mgh} & 0 & 148 & 148 & \texttt{bsp} & 0 & 37 & 37 \\
\texttt{sby} & 0 & 358 & 358 & \texttt{dwr} & 0 & 274 & 274 & \texttt{leh} & 0 & 145 & 145 & \texttt{xog} & 1 & 36 & 37 \\
\texttt{knf} & 0 & 355 & 355 & \texttt{lsm} & 0 & 269 & 269 & \texttt{lmp} & 0 & 142 & 142 & \texttt{dur} & 0 & 28 & 28 \\
\texttt{bas} & 0 & 354 & 354 & \texttt{idu} & 0 & 266 & 266 & \texttt{bim} & 0 & 136 & 136 & \texttt{bwu} & 0 & 26 & 26 \\
\texttt{bib} & 0 & 354 & 354 & \texttt{nyo} & 0 & 265 & 265 & \texttt{ati} & 0 & 135 & 135 & \texttt{dug} & 0 & 26 & 26 \\
\texttt{xrb} & 0 & 354 & 354 & \texttt{gnd} & 0 & 263 & 263 & \texttt{vid} & 0 & 135 & 135 & \texttt{cgg} & 22 & 0 & 22 \\
\texttt{vun} & 0 & 352 & 352 & \texttt{nim} & 0 & 260 & 260 & \texttt{kck} & 0 & 130 & 130 & \texttt{nse} & 0 & 21 & 21 \\
\texttt{izr} & 0 & 347 & 347 & \texttt{keo} & 0 & 259 & 259 & \texttt{hae} & 0 & 127 & 127 & \texttt{pkb} & 0 & 18 & 18 \\
\texttt{fal} & 0 & 342 & 342 & \texttt{sgw} & 0 & 259 & 259 & \texttt{nus} & 0 & 127 & 127 & \texttt{vag} & 0 & 18 & 18 \\
\texttt{blh} & 0 & 341 & 341 & \texttt{udu} & 0 & 251 & 251 & \texttt{mwn} & 0 & 124 & 124 & \texttt{dks} & 3 & 10 & 13 \\
\texttt{toh} & 0 & 338 & 338 & \texttt{ogo} & 0 & 248 & 248 & \texttt{ndh} & 0 & 123 & 123 & \texttt{ktj} & 0 & 13 & 13 \\
\texttt{ziw} & 0 & 338 & 338 & \texttt{ken} & 0 & 245 & 245 & \texttt{zdj} & 0 & 122 & 122 & \texttt{tuv} & 0 & 13 & 13 \\
\texttt{biv} & 0 & 337 & 337 & \texttt{yao} & 0 & 243 & 243 & \texttt{ruf} & 0 & 116 & 116 & \texttt{lem} & 0 & 9 & 9 \\
\texttt{hag} & 0 & 332 & 332 & \texttt{gso} & 0 & 241 & 241 & \texttt{fan} & 0 & 104 & 104 & \texttt{iri} & 0 & 8 & 8 \\
\texttt{kus} & 0 & 332 & 332 & \texttt{pem} & 0 & 240 & 240 & \texttt{ajg} & 0 & 102 & 102 & \texttt{ttq} & 0 & 8 & 8 \\
\texttt{lef} & 0 & 332 & 332 & \texttt{kri} & 0 & 238 & 238 & \texttt{nuj} & 0 & 98 & 98 & \texttt{wob} & 0 & 8 & 8 \\
\texttt{mqb} & 0 & 332 & 332 & \texttt{cko} & 0 & 224 & 224 & \texttt{sil} & 0 & 95 & 95 & \texttt{nmz} & 0 & 6 & 6 \\
\texttt{fat} & 0 & 330 & 330 & \texttt{kpe} & 0 & 224 & 224 & \texttt{ikk} & 0 & 88 & 88 & \texttt{mwm} & 0 & 5 & 5 \\
\texttt{kpz} & 0 & 329 & 329 & \texttt{nhr} & 0 & 222 & 222 & \texttt{soy} & 0 & 85 & 85 & \texttt{kuj} & 0 & 4 & 4 \\
\texttt{yre} & 0 & 329 & 329 & \texttt{knc} & 0 & 212 & 212 & \texttt{ish} & 0 & 82 & 82 & \texttt{kqy} & 0 & 3 & 3 \\
\texttt{hig} & 0 & 321 & 321 & \texttt{gng} & 0 & 210 & 210 & \texttt{myk} & 0 & 82 & 82 & \texttt{bwq} & 0 & 2 & 2 \\
\texttt{gbo} & 0 & 320 & 320 & \texttt{dga} & 0 & 208 & 208 & \texttt{ttj} & 0 & 80 & 80 & \texttt{daf} & 0 & 2 & 2 \\
\texttt{knk} & 0 & 320 & 320 & \texttt{nyy} & 0 & 208 & 208 & \texttt{ktu} & 2 & 76 & 78 & \texttt{fub} & 0 & 2 & 2 \\
\texttt{akp} & 0 & 315 & 315 & \texttt{ted} & 0 & 207 & 207 & \texttt{sxb} & 0 & 77 & 77 & \texttt{mhi} & 0 & 2 & 2 \\
\texttt{sig} & 0 & 313 & 313 & \texttt{ewo} & 0 & 203 & 203 & \texttt{ldi} & 0 & 76 & 76 & \texttt{arq} & 0 & 1 & 1 \\
\texttt{bus} & 0 & 312 & 312 & \texttt{kdi} & 0 & 195 & 195 & \texttt{tsw} & 0 & 72 & 72 & \texttt{ikw} & 0 & 1 & 1 \\
\texttt{kxc} & 0 & 312 & 312 & \texttt{aba} & 0 & 193 & 193 & \texttt{mnk} & 0 & 70 & 70 & \texttt{lol} & 0 & 1 & 1 \\
\texttt{bud} & 0 & 308 & 308 & \texttt{rng} & 2 & 187 & 189 & \texttt{ige} & 0 & 67 & 67 & \texttt{myx} & 0 & 1 & 1 \\
\texttt{dgi} & 0 & 308 & 308 & \texttt{mur} & 0 & 185 & 185 & \texttt{nyf} & 0 & 66 & 66 & \texttt{srr} & 0 & 1 & 1 \\
\texttt{sur} & 0 & 308 & 308 & \texttt{guk} & 0 & 176 & 176 & \texttt{muy} & 0 & 58 & 58 & \texttt{wes} & 1 & 0 & 1 \\
\bottomrule
\end{tabular}}
\addtocounter{table}{-1}
\caption[Confirmed African documents per language, continued]{Confirmed African documents per language, continued (languages 161--316). Columns are as above.}
\end{table*}

\section{Human review design}
\label{app:review}

\paragraph{Sampling frame.} The sampler draws up to 100 documents per language from the cleaned, deduplicated corpus, deduplicating on a content-prefix hash and requiring 300 characters, and reads the text of sources with permissive licences first, so that one large source with a restrictive licence cannot use up the per-language quota. Of the 259 languages, 102 reach the full hundred, 149 hold between one and 99 with a median of three, and 8 hold none. Those eight hold none for two different reasons. Four have no reviewable text of their own, so we assign their reviewers to a sibling code that does reach a full hundred: \lang{swa} to \lang{swh}, \lang{orm} and \lang{orx} to \lang{gaz}, and \lang{mlg} to \lang{plt}. This only decides which reviewers read the text; the languages are not merged, and each code is counted and tokenised separately. The other four are held back for reasons other than licensing: \lang{bbj}, \lang{lgg} and \lang{xsm} have no document reaching the 300-character minimum, and \lang{gpe}'s text comes from Wikipedia, which is outside the set of sources the review draws on. By source the sample is MADLAD-400 4,775 documents over 55 languages, GlotCC-v1 3,925 over 209, \fw 1,708 over 22 and HPLT-v2 1,264 over 14: GlotCC-v1 gives the widest reach and MADLAD-400 the most text.

\paragraph{Why 259 and not 254.} Five of the 259 languages are not among the 254 of \S\ref{sec:coverage}. Oro (\lang{orx}) and Ghanaian Pidgin (\lang{gpe}) have text only from AfroLM and Wikipedia, which no web-crawl source shares, and Ghomálá' (\lang{bbj}), Lugbara (\lang{lgg}) and Kasem (\lang{xsm}) hold no document reaching the 300-character minimum.

\paragraph{Schema.} Language: whether the document is in the declared language, with \emph{related variety} (right cluster, wrong code), \emph{wrong African language}, \emph{non-African}, \emph{mixed} and \emph{cannot tell} as distinct answers, plus the actual language where it is not the declared one. Script: correct, diacritics stripped, wrong script. Quality: fluency on five points, and whether the text reads as written, machine-translated or model-generated. Extraction: clean body text, boilerplate left behind, truncated, or merged junk. Content type, against the seven topics of the automatic profile. Safety: hate, sexual content, child sexual abuse material with a hard stop, or personal data, any of which quarantines the document from release. Finally the reviewer's own judgment on whether to keep it, and free text towards the error taxonomy.

\paragraph{Thin languages.} 149 of the 259 languages hold between one and 99 reviewable documents, with a median of three, which supports no per-language rate; we report rates only for languages with at least 30 reviewed documents and group the rest by family.

\paragraph{Reliability.} Each document in this round is annotated by one reviewer, so the round supports no agreement measure. A later round will have part of each language annotated twice.

\paragraph{What is reported.} Per-language and per-source confirmation rates with Wilson intervals; the precision of AfroLID alone, GlotLID alone and their consensus, scored against the human judgments, which tests the two models our acceptance rule combines; and an error taxonomy with the confusion matrix cross-checked against Appendix~\ref{app:lid}.

\section{Domain profile}
\label{sec:profile}
\label{app:profile}
\label{sec:classifier}

We profiled only \africcseed and the \fw subset, 10,215,418 documents, and the profile is not informative. It was computed before 7,354 pages were removed from \africcseed, 6,851 whose top GlotLID label is a pivot language and 503 under four non-African codes, Polish, Thai, Romanian and Danish, that had been mapped to African languages of the same name, so it includes them. A URL and host heuristic labels 99.7\% of them \texttt{other}. A topic classifier we fine-tuned from AfroXLMR-base \citep{alabi-etal-2022-adapting} on MasakhaNEWS \citep{adelani-etal-2023-masakhanews}, with an added \texttt{other} class (90.68\% test accuracy; Appendix~\ref{app:detail}), covers 16 languages, so 61\% of the subset is never scored, and of the 4.0M documents it scores 92\% fall in \texttt{other}. We will release the classifier and the labels but draw no conclusion about the corpus's content from them.

\section{Per-language LID agreement}
\label{app:lid}

With the pivot rows excluded, as the metric requires, both models return a label but not the same code for 16,018 \africcseed documents. For 8,491 of them (53.0\%) the two codes are a macrolanguage and its member or a close-language pair, which the relaxed metric counts as agreement; of the remaining 7,527, 4,582 are cross-family and 2,945 same-family. The most frequent confusions are between close or same-family languages: Northern Sotho read as Tswana, Tigrinya as Amharic, Kirundi as Kinyarwanda, and Dagbani or Lingala as whichever covered language is nearest. The cross-family remainder is dominated by a few languages AfroLID covers poorly, Malagasy read as Somali being the largest pair. CommonLID found the same pattern at benchmark scale \citep{suarez-etal-2026-commonlid}.

\Cref{tab:lid-agreement-full} gives strict and relaxed agreement for every language with at least 200 \africcseed documents, \Cref{tab:family-confirmation} rolls the relaxed figure up by family, \Cref{tab:disagreement-composition} shows how the disagreements are related, and \Cref{tab:confusion-full} lists the 25 most frequent confusion pairs. Rates come from the saved per-document predictions, with \africcseed read in full. \Cref{tab:confusion-full} counts declared label against the model's guess over \africcseed and the \fw subset, with the non-African pivot rows excluded.

Only the two sources we built ourselves appear here. Two-model agreement needs two independent models to have run on the same document, which is true only of \africcseed. The four integrated corpora were re-confirmed with GlotLID alone, and that re-confirmation is itself the acceptance test, so reporting it as agreement would always give close to 100\% and say nothing about the labels.

\begin{table}[t]
\centering\small
\begin{tabular}{lrr}
\toprule
\textbf{family} & \textbf{docs} & \textbf{relaxed} \\
\midrule
Niger-Congo & 30,728 & 89.8\% \\
Afro-Asiatic & 24,502 & 93.3\% \\
Austronesian & 8,340 & 73.8\% \\
Indo-European & 2,125 & 68.6\% \\
Khoe-Kwadi & 32 & 78.1\% \\
Nilo-Saharan & 3 & 33.3\% \\
\bottomrule
\end{tabular}
\caption{Relaxed two-model agreement on \africcseed by language family. \emph{docs} counts all 65,730 documents; the rate is over the documents for which both models returned a label, which excludes the Arabic dialects.}
\label{tab:family-confirmation}
\end{table}

\begin{table}[t]
\centering\small
\resizebox{\columnwidth}{!}{
\begin{tabular}{lrr}
\toprule
\textbf{relationship} & \textbf{documents} & \textbf{share} \\
\midrule
macrolanguage or close-language pair & 8,491 & 53.0\% \\
cross-family & 4,582 & 28.6\% \\
same-family & 2,945 & 18.4\% \\
\midrule
\textbf{total} & \textbf{16,018} & 100\% \\
\bottomrule
\end{tabular}
}
\caption{How the two models' labels are related on the 16,018 \africcseed documents where both returned a label but not the same code. The relaxed metric counts the first row as agreement.}
\label{tab:disagreement-composition}
\end{table}
\begin{table}[t]
\centering\small\setlength{\tabcolsep}{4pt}
\resizebox{\columnwidth}{!}{
\begin{tabular}{llrrr}
\toprule
\textbf{lang} & \textbf{family} & \textbf{docs} & \textbf{strict} & \textbf{relaxed} \\
\midrule
swh & Niger-Congo & 17,261 & 99.5\% & 99.9\% \\
som & Afro-Asiatic & 13,087 & 96.6\% & 96.6\% \\
plt & Austronesian & 8,340 & 0.0\% & 73.8\% \\
tir & Afro-Asiatic & 6,346 & 98.6\% & 98.6\% \\
kin & Niger-Congo & 3,392 & 98.1\% & 98.1\% \\
nso & Niger-Congo & 2,106 & 34.1\% & 34.1\% \\
run & Niger-Congo & 1,956 & 30.5\% & 95.7\% \\
hau & Afro-Asiatic & 1,885 & 51.3\% & 51.3\% \\
lin & Niger-Congo & 1,609 & 64.4\% & 64.4\% \\
afr & Indo-European & 1,502 & 96.3\% & 96.3\% \\
amh & Afro-Asiatic & 1,154 & 98.1\% & 98.1\% \\
sot & Niger-Congo & 1,015 & 70.7\% & 99.0\% \\
arz (Ar.\,dial.) & Afro-Asiatic & 925 & -- & -- \\
gaz & Afro-Asiatic & 716 & 0.0\% & 94.7\% \\
pcm & Indo-European & 613 & 0.7\% & 0.7\% \\
dag & Niger-Congo & 564 & 0.0\% & 0.0\% \\
sna & Niger-Congo & 472 & 96.8\% & 96.8\% \\
zul & Niger-Congo & 401 & 85.8\% & 88.0\% \\
yor & Niger-Congo & 357 & 48.2\% & 48.2\% \\
ary (Ar.\,dial.) & Afro-Asiatic & 349 & -- & -- \\
lug & Niger-Congo & 315 & 91.4\% & 91.4\% \\
ibo & Niger-Congo & 217 & 87.1\% & 87.1\% \\
\midrule
\textbf{overall} &  & \textbf{65,730} & \textbf{73.7\%} & \textbf{88.3\%} \\
\bottomrule
\end{tabular}
}
\caption{Per-language two-model agreement on \africcseed, AfroLID against GlotLID, for the languages with at least 200 documents, computed from the saved per-document predictions. Strict requires the same code; relaxed also accepts a macrolanguage and its member and close-language pairs (\S\ref{sec:lid-agreement}). The Arabic dialects show -- because AfroLID abstains on them by design. In the overall row the strict figure is a share of all 65,730 documents and the relaxed figure a share of the 64,454 for which both models returned a label.}
\label{tab:lid-agreement-full}
\end{table}
\begin{table*}[t]
\centering\small
\begin{tabular}{llrll}
\toprule
\textbf{declared} & \textbf{guessed} & \textbf{count} & \textbf{relationship} & \textbf{families} \\
\midrule
plt & som & 2,052 & cross-family & Austronesian / Afro-Asiatic \\
nso & tsn & 1,321 & same-family & Niger-Congo / Niger-Congo \\
pcm & swh & 739 & cross-family & Indo-European / Niger-Congo \\
dag & wol & 259 & same-family & Niger-Congo / Niger-Congo \\
som & fon & 230 & cross-family & Afro-Asiatic / Niger-Congo \\
pcm & wol & 199 & cross-family & Indo-European / Niger-Congo \\
dag & swh & 184 & same-family & Niger-Congo / Niger-Congo \\
pcm & amh & 176 & cross-family & Indo-European / Afro-Asiatic \\
tir & amh & 91 & same-family & Afro-Asiatic / Afro-Asiatic \\
lin & wol & 88 & same-family & Niger-Congo / Niger-Congo \\
plt & dyu & 88 & cross-family & Austronesian / Niger-Congo \\
som & hau & 88 & same-family & Afro-Asiatic / Afro-Asiatic \\
lin & hau & 86 & cross-family & Niger-Congo / Afro-Asiatic \\
lin & swh & 83 & same-family & Niger-Congo / Niger-Congo \\
lin & yat & 79 & same-family & Niger-Congo / Niger-Congo \\
dag & kin & 75 & same-family & Niger-Congo / Niger-Congo \\
lin & lem & 72 & same-family & Niger-Congo / Niger-Congo \\
som & swa & 71 & cross-family & Afro-Asiatic / Niger-Congo \\
lin & ful & 68 & same-family & Niger-Congo / Niger-Congo \\
run & hau & 54 & cross-family & Niger-Congo / Afro-Asiatic \\
kin & wol & 46 & same-family & Niger-Congo / Niger-Congo \\
som & wol & 44 & cross-family & Afro-Asiatic / Niger-Congo \\
pcm & swa & 40 & cross-family & Indo-European / Niger-Congo \\
afr & kin & 35 & cross-family & Indo-European / Niger-Congo \\
zul & nbl & 34 & same-family & Niger-Congo / Niger-Congo \\
\bottomrule
\end{tabular}
\caption{The 25 most frequent confusion pairs over \africcseed and the \fw subset, declared label against the model's guess, with the non-African pivot rows excluded. Declared \lang{plt} is retained because Malagasy is an African language, so \lang{plt}/\lang{som} is a mislabel between an Austronesian and an Afro-Asiatic language, not an effect of the pivot languages.}
\label{tab:confusion-full}
\end{table*}

\end{document}